\documentclass[10pt,twocolumn,letterpaper]{article}

\usepackage{cvpr} % Camera-ready typesetting
\toggletrue{cvprpagenumbers} % Retain page numbers for the arXiv version
\definecolor{FNcolor}{HTML}{E69F00}
\definecolor{FPcolor}{HTML}{CC3311}

\definecolor{linkblue}{rgb}{0.21,0.49,0.74}
\usepackage[pagebackref,breaklinks,colorlinks,allcolors=linkblue]{hyperref}

\title{Coherence Can Mislead:\\Lifting Evidence for Event-Based Tiny Object Segmentation}
\author{%
Yutong Yang$^{1}$\quad Ziheng Wang$^{1}$\quad Xiaohan Xu$^{1}$\\
Mingbo Yang$^{1}$\quad Chaolang Li$^{1}$\quad Pengwen Dai$^{1,*}$\\[0.3em]
$^{1}$Sun Yat-sen University\\[0.2em]
{\small $^{*}$Corresponding author: \href{mailto:daipw@mail.sysu.edu.cn}{\texttt{daipw@mail.sysu.edu.cn}}}
}

\begin{document}
\maketitle
\begin{abstract}
Existing methods for event-based tiny object segmentation
often rely on coherent event patterns in space and time
to distinguish targets from background.
% However, due to the event
% generation mechanism, this cue alone can be unreliable since tiny objects may not produce continuous
% event traces and moving backgrounds can generate dense,
% coherent responses.
% Moreover, hierarchical aggregation can further weaken
% the already scarce evidence of targets.
However, due to the event generation mechanism, this cue
alone can be unreliable when tiny objects trigger only sparse events or moving
backgrounds generate dense and coherent responses. 
% Hierarchical aggregation can further weaken the already limited target evidence.
Such sparse target evidence can be further weakened
during feature downsampling and aggregation.
Motivated by these observations, we propose EviLift, which lifts per-event evidence for reliable event-wise segmentation. Specifically, EviLift introduces Scene-Shared Normalization (SSN) and Local Count Encoding (LCE) to account for varying
observation conditions through scene-level references and
local observation support.
Its Paired Cross-Scale Transport (PCT) preserves fine-scale details and completes
cross-scale connections to retain scarce discriminative
evidence of tiny targets.
During training, Reliability-Constrained Supervision (RCS)
adjusts event-wise loss weights according to neighborhood
reliability under class-wise weight budgets, mitigating
the influence of unreliable neighborhoods. Experiments on EV-UAV and FRED demonstrate that EviLift achieves state-of-the-art performance, surpassing the best prior method on EV-UAV by 15.59 and 14.08 percentage points in IoU and ACC, respectively.
\end{abstract}

\section{Introduction}
\label{sec:intro}
Tiny object discovery plays a vital role in airspace surveillance~\cite{huang2024antiuav410,magrini2025fred}, autonomous driving~\cite{cheng2023towards,kim2024weakly}, and maritime search and rescue~\cite{varga2022seadronessee}. 
However, the task remains highly challenging because tiny targets often occupy only a few pixels, offering scarce appearance cues against background clutter~\cite{cheng2023towards,zust2023lars,zhang2025saist}, while rapid motion may further degrade these cues through motion blur and large inter-frame displacements. Existing frame-based methods improve target representations through multi-scale fusion and contextual
aggregation~\cite{wang2021hrnet,xie2021segformer,yuan2020ocr}, nested cross-level interactions~\cite{li2023dnanet,wu2023uiunet}, or frequency-aware discrimination~\cite{sun2025set,li2026dyfclt,yuan2026seeing}, yet remain fundamentally bottlenecked by the limited frame rate and dynamic range of conventional cameras~\cite{sun2022ess,li2024eventlowlight,magrini2025evflying}.

\begin{figure}[t]
  \centering
  \includegraphics[width=\linewidth]{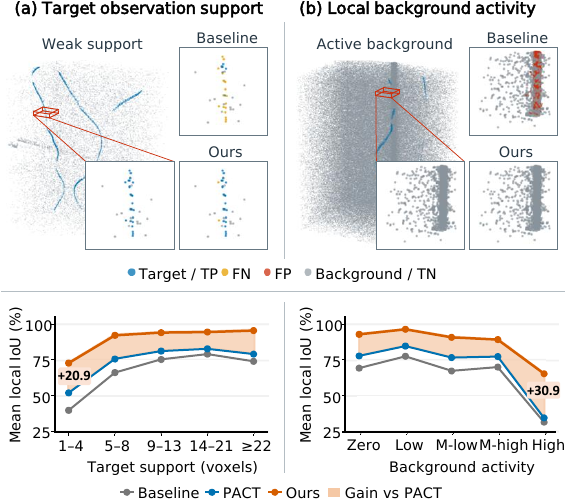}
  \caption{Influence of (a) target observation support and
(b) local background activity on segmentation. EviLift reduces \textcolor{FNcolor}{missed target events} and \textcolor{FPcolor}{false positives} compared with the baseline. Bottom curves show mean local intersection over union (IoU), where higher values indicate more accurate segmentation.}
  \label{fig:observation_support}
\end{figure}

Event cameras address these limitations by asynchronously recording per-pixel brightness changes with microsecond resolution, high dynamic range, and low latency~\cite{gallego2022survey,gehrig2024low}, enabling advances in event-based object
discovery~\cite{gehrig2023recurrent,peng2023get,peng2024sast,luo2024spikeyolo}.
Recent event-wise segmentation methods~\cite{chen2025evuav,he2026persistence} build on sparse
convolutional frameworks for 3D segmentation
~\cite{graham2018submanifold,choy20194d} to classify each
event in a spatiotemporal point cloud as target or background.
For instance, these methods weight event-wise losses using neighborhood confidence~\cite{chen2025evuav}, constrain trajectory topology~\cite{he2026persistence}, enforce advection consistency along velocity fields~\cite{guo2026pact}, or accumulate motion evidence along serialized paths~\cite{wu2026pointevent}. 
Despite their different designs, these methods exploit
spatiotemporal coherence in target motion as a key cue
for distinguishing target events from background activity.

Such coherence, however, is not always a reliable cue,
as events are triggered only when a pixel's
log-intensity change reaches a threshold
~\cite{gallego2022survey,graca2023shining}.
Consequently, a tiny object may yield only sparse events, particularly when moving slowly~\cite{iaboni2022event,wang2024visevent}, while a moving background edge can produce dense, coherent ones~\cite{gallego2022survey,yan2026m2euav}. 
As shown in \cref{fig:observation_support}, segmentation is increasingly
difficult as target support weakens or background activity
increases.
Specifically, the baseline method~\cite{chen2025evuav} misses
weakly supported target events and misclassifies a coherent
background structure. These errors highlight the ambiguity of local coherence,
motivating us to interpret local responses in light of
local sparsity and scene-level statistics. 
Moreover, hierarchical downsampling aggregates broader context to capture motion patterns but can blur target--background distinctions~\cite{sun2025fastadapter}, and 
limited kernel coverage can leave cross-scale connections incomplete, further weakening
the already scarce evidence of tiny targets.
\cref{fig:observation_support} also shows that EviLift outperforms the best prior method across
all groups, with the largest gains under
weak target support and high background activity, highlighting its robustness to these challenging conditions.

Inspired by these observations, we propose \textbf{EviLift},
which lifts per-event evidence for tiny object segmentation. To disambiguate local responses across varying scenes and
observation densities, Scene-Shared Normalization (SSN)
provides a scene-level reference, while Local Count Encoding
(LCE) encodes local observation support for subsequent layers. To preserve the discriminative value of scarce target evidence
across scales, we introduce
Paired Cross-Scale Transport (PCT), where Detail-Preserving Cross-Scale Refinement (DPCR) incorporates coarse-scale context while
retaining fine-scale details, and Paired Connectivity Completion (PCC) extends cross-scale coverage,
enabling more active voxels to contribute to aggregation. To limit the influence of unreliable neighborhood evidence
during training, Reliability-Constrained Supervision (RCS)
adapts event-wise loss weights to neighborhood reliability
while preserving class-wise weight budgets. Together, these designs enable EviLift to achieve state-of-the-art performance on both EV-UAV and FRED. 

Our main contributions are as follows.

\begin{itemize}
    \item We reveal that spatiotemporal coherence alone cannot reliably
    distinguish tiny targets from background activity. We combine
    Scene-Shared Normalization and Local Count Encoding to improve
    the discriminability of event representations across different observation
    conditions.

    \item We propose Paired Cross-Scale Transport that preserves
    fine-scale residuals and restores missing cross-scale connections,
    protecting scarce target evidence from being overwhelmed by
    background responses.

    \item We introduce Reliability-Constrained Supervision that adjusts
    event-wise training weights according to neighborhood reliability
    within class-wise weight budgets, reducing the influence of unreliable neighborhoods.
\end{itemize}

\section{Related Work}

\subsection{2D Image Semantic Segmentation}

2D image semantic segmentation has advanced through high-resolution representations~\cite{wang2021hrnet}, hierarchical Transformers~\cite{xie2021segformer}, and mask-based and unified segmentation~\cite{zhang2021knet,cheng2022mask2former,jain2023oneformer,li2023maskdino}. HRNet preserves resolution through parallel multi-resolution branches~\cite{wang2021hrnet}, SegFormer combines hierarchical Transformer features with a lightweight MLP decoder~\cite{xie2021segformer}, and Mask2Former employs masked cross-attention~\cite{cheng2022mask2former}. However, conventional frame acquisition is susceptible to motion blur and limited temporal sampling in fast-moving scenes, motivating motion-sensitive sensing with higher temporal resolution~\cite{gallego2022survey}.

\subsection{3D Representation Learning and Segmentation}

Sparse 3D learning extracts point-cloud features through neighborhoods or sparse voxels~\cite{tang2020spvnas,lai2022stratified,lai2023sphereformer,robert2023superpoint}. RandLA-Net uses random sampling and local aggregation~\cite{hu2020randlanet}, KPConv employs kernel-point convolutions~\cite{thomas2019kpconv}, Point Transformer V3 uses serialized attention~\cite{wu2024ptv3}, and Cylinder3D adopts cylindrical partitioning for nonuniform LiDAR points~\cite{zhu2021cylinder3d}. These techniques extend to event-based spatiotemporal segmentation, representing events as sparse $(x,y,t)$ points~\cite{mitrokhin2020event,bolten2023semantic,he2026persistence}. For tiny targets, coarse aggregation may obscure discriminative details, while insufficient temporal kernel coverage in strided sparse voxel hierarchies can leave active sites without cross-scale connections.

\subsection{Event-based Object Discovery}

Event-based object discovery includes box-level detection and fine-grained segmentation. Conventional detectors process accumulated event frames~\cite{chen2025evuav,liu2016ssd,ren2015faster,zhu2021deformable,wang2024yolov10}, while specialized models use spiking networks~\cite{su2023emsyolo,luo2024spikeyolo}, grouped tokens~\cite{peng2023get}, recurrent features~\cite{perot2020red,gehrig2023recurrent}, or scene-adaptive sparse attention~\cite{peng2024sast}. Bounding boxes offer coarse localization rather than event-wise labels. For segmentation, methods predict 2D semantic maps~\cite{alonso2019evsegnet,sun2022ess} or operate on spatiotemporal points. EV-SpSegNet~\cite{chen2025evuav} combines sparse feature aggregation with a spatiotemporal correlation loss (STC) that weights event-wise supervision using neighborhood predictions. SpTopoNet~\cite{he2026persistence} constrains trajectory topology, PACT~\cite{guo2026pact} propagates features along velocity fields, and PointEvent~\cite{wu2026pointevent} accumulates serialized motion evidence. However, shared pixel-level predictions within a temporal interval may obscure event-specific distinctions. More importantly, motion coherence is not necessarily target-specific: weak targets may produce fragmented responses, while moving backgrounds can generate coherent activity. Neighborhood-based loss weighting may underweight target events when observations are sparse or neighboring predictions are misleading.

Complementing motion-continuity modeling, EviLift interprets event responses using current-sample statistics and local active-voxel counts. Paired residual-based refinement retains voxel-specific details, while paired encoder--decoder paths complete missing cross-scale connections. Reliability-constrained supervision limits excessive neighborhood-induced downweighting under class-wise loss-weight budgets, improving event-wise segmentation under weak target support and active background.

\section{Method}
\subsection{Overview}
\begin{figure*}[t]
    \centering
    \includegraphics[width=0.9\textwidth]{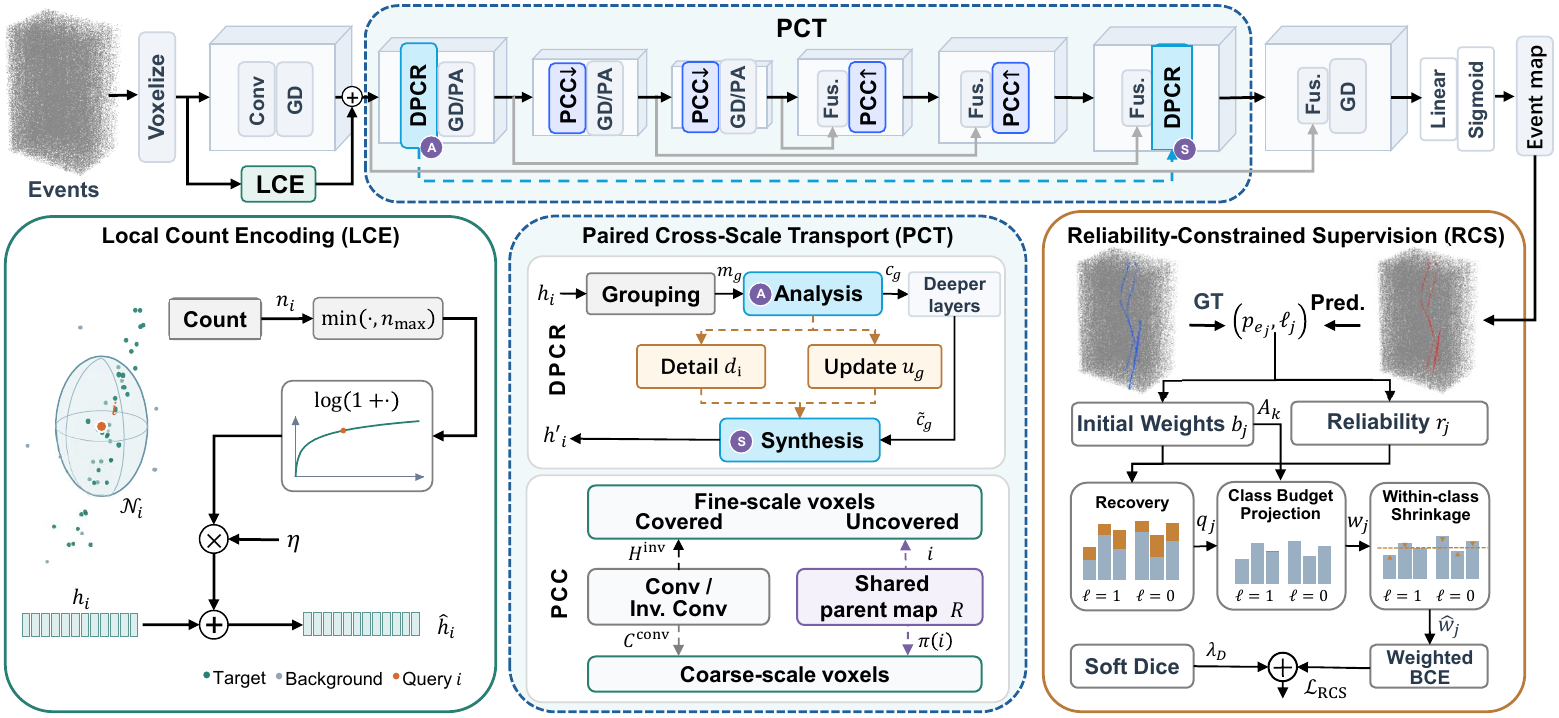}
    \caption{Overview of EviLift. LCE illustrated for a query voxel. PCT with Detail-Preserving Cross-Scale Refinement (DPCR) and Paired Connectivity Completion (PCC). RCS from initial event weights and neighborhood reliability to the final loss.}
    \label{fig:architecture}
\end{figure*}

As shown in \cref{fig:architecture}, EviLift builds on
the sparse encoder--decoder of EV-SpSegNet~\cite{chen2025evuav}.
Given events \(e_{j}=(x_{j},y_{j},t_{j},\rho_{j})\), where \((x_{j},y_{j})\), \(t_{j}\), and \(\rho_{j}\) denote spatial coordinates, timestamp, and polarity, we voxelize the events and average their input features within each active voxel.
We denote the feature of active voxel $i$ by $h_{i}$. 
Scene-Shared Normalization (SSN) replaces batch
normalization in the encoder and decoder to establish
a statistical reference for the current sample. 
After the first encoder block, Local Count Encoding (LCE)
adds local active voxel count information to its output
features. 
These features then enter PCT, which comprises
Detail-Preserving Cross-Scale Refinement (DPCR) and
Paired Connectivity Completion (PCC).
DPCR retains voxel-specific detail at the first scale
transition, while PCC
completes cross-scale connections
at the subsequent two transitions. 
After decoding to the input voxel resolution, voxel-level target
probabilities are mapped back to the original events.
During training, Reliability-Constrained Supervision (RCS) combines weighted event-wise
classification with a foreground overlap loss.

\subsection{Scene-Shared Normalization}
\begin{figure}[t]
  \centering
  \includegraphics[width=0.9\linewidth]{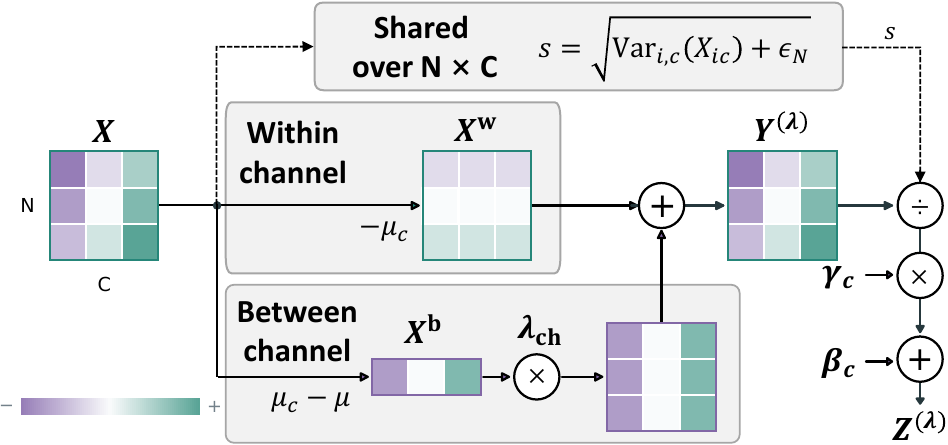}
    \caption{Illustration of Scene-Shared Normalization (SSN). The example uses a $3\times3$ feature matrix.}
  \label{fig:ssn}
\end{figure}

Event activity varies across scenes, motivating current-sample statistics. As illustrated in \cref{fig:ssn}, SSN preserves differences in average
responses across channels as well as variation within
each channel.

For an input sample, let $X\in\mathbb R^{N\times C}$ contain the features of its $N$ active voxels,
where $X_{ic}$ is the response of channel $c$ at voxel $i$.
Let $\mu$ and
$\mu_{c}$ denote the overall mean and the mean of channel \(c\) over the active voxels. We define the
within-channel deviation and between-channel offset as
\begin{equation}
X^{\mathrm{w}}_{ic}=X_{ic}-\mu_{c},
\qquad
X^{\mathrm{b}}_{c}=\mu_{c}-\mu.
\end{equation}
Centering each channel removes the differences
between channel means captured by $X^{\mathrm{b}}_{c}$.
We therefore combine the two components as
\begin{equation}
Y_{ic}^{(\lambda)}
=X^{\mathrm{w}}_{ic}
+\lambda_{\mathrm{ch}}X^{\mathrm{b}}_{c},
\label{eq:ssn_channel_mix}
\end{equation}
where $\lambda_{\mathrm{ch}}\in[0,1]$ controls the retention
of channel mean differences. Since $\sum_{i} X^{\mathrm{w}}_{ic}=0$, the total variance decomposes as
\begin{equation}
\operatorname{Var}_{i,c}(X_{ic})
=
\operatorname{Var}_{i,c}(X^{\mathrm{w}}_{ic})
+
\operatorname{Var}_{c}(X^{\mathrm{b}}_{c}),
\label{eq:ssn_variance}
\end{equation}
where \(\operatorname{Var}_{i,c}\) denotes the population variance over all voxel--channel pairs, and \(\operatorname{Var}_{c}\) over channels. Using this total variance
as a common scale, SSN computes
\begin{equation}
\begin{aligned}
s^2=\operatorname{Var}_{i,c}(X_{ic})+\epsilon_{N},
\quad
Z_{ic}^{(\lambda)}=\gamma_{c}\frac{Y_{ic}^{(\lambda)}}{s}+\beta_{c}.
\end{aligned}
\label{eq:ssn}
\end{equation}
Here, $\gamma_{c} and \beta_{c}$ are
learnable channel-wise affine parameters. Training and
inference both use current-sample statistics. At
$\lambda_{\mathrm{ch}}=1$, SSN is equivalent to
single-group GroupNorm~\cite{wu2018gn} applied to
a tensor of shape $[1,C,N]$.

\subsection{Local Count Encoding}
Event sampling is uneven across space and time, so similar
feature responses may arise under different observation
densities. LCE complements learned features with local
active voxel counts, allowing subsequent layers to interpret
responses together with their observation conditions.

Let \(\mathcal N_{i}\) be the set of active voxels whose offsets \((\Delta x,\Delta y,\Delta t)\) from voxel \(i\) satisfy
\begin{equation}
(\Delta x)^2+(\Delta y)^2+
(\Delta t/s_{t})^2\leq r^2,
\end{equation}
where \(r\) is the neighborhood radius and \(s_{t}\) is the temporal scaling factor. The local count \(n_{i}=|\mathcal N_{i}|\) includes voxel \(i\) itself.
LCE incorporates the local count into voxel features through
a learnable additive encoding:
\begin{equation}
\widehat h_{i}=h_{i}+
\eta\log\!\left(1+\min(n_{i},n_{\max})\right).
\label{eq:lce}
\end{equation}
Log scaling compresses large counts more strongly. The learnable
channel-wise vector $\eta$ is initialized to zero.

\subsection{Paired Cross-Scale Transport}
Sparse target observations benefit from coarse-scale
context, but aggregation can obscure voxel-specific
detail and incomplete kernel coverage limits context
propagation to some active voxels. PCT combines Detail-Preserving Cross-Scale Refinement
(DPCR) to preserve voxel-specific detail with subsequent
Paired Connectivity Completion (PCC) to extend
cross-scale coverage to these voxels.

\subsubsection{Detail-Preserving Cross-Scale Refinement}
\begin{figure}[t]
  \centering
  \includegraphics[width=0.8\linewidth]{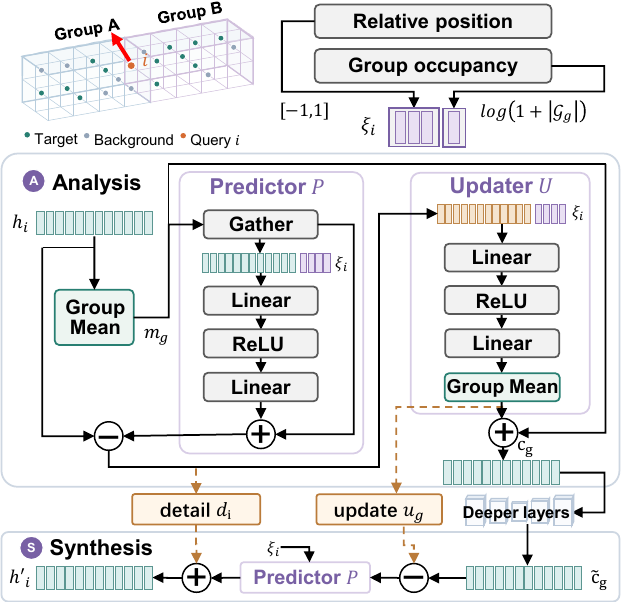}
    \caption{Illustration of Detail-Preserving Cross-Scale Refinement (DPCR). It uses query voxel $i$ in a $2\times2\times4$ group as an example.}
  \label{fig:dpcr}
\end{figure}

Coarse-scale context helps capture motion patterns from sparse target observations, but aggregation can obscure fine-scale cues that distinguish target events from background. Inspired by lifting schemes~\cite{sweldens1996lifting}, DPCR
(\cref{fig:dpcr}) retains voxel-specific residuals
during analysis and combines them with decoded
coarse-scale context during synthesis to refine voxel features, allowing each voxel to benefit
from broader motion context while retaining its
fine-scale distinctions.

Let $h_{i}$ denote the feature
of active voxel $i$ entering DPCR. We group active
voxels by $g(i)=\lfloor v_{i}/\mathbf{s}\rfloor$, where
$v_{i}$ is the voxel coordinate, and
$\mathbf{s}\in\mathbb N^{3}$ is the stride.
For each nonempty group $\mathcal G_{g}=\{i:g(i)=g\}$,
the mean feature is
\begin{equation}
m_{g}=\frac{1}{|\mathcal G_{g}|}
\sum_{i\in\mathcal G_{g}}h_{i}.
\label{eq:group_mean}
\end{equation}

During analysis, we predict voxel features from their
group mean and retain the prediction residuals. To distinguish voxels within each group, $\xi_{i}\in\mathbb R^4$
concatenates within-group coordinates normalized to
$[-1,1]$ and the log occupancy $\log(1+|\mathcal G_{g}|)$. A predictor $P$ estimates voxel features from a group feature $a$:
\begin{equation}
P(a,\xi)=a+f_{P}([a;\xi]),
\qquad a\in\mathbb R^C.
\label{eq:predictor}
\end{equation}
For voxel $i$, we gather its group feature $m_{g(i)}$
and retain the detail residual:
\begin{equation}
d_{i}=h_{i}-P(m_{g(i)},\xi_{i}).
\label{eq:detail}
\end{equation}

An updater $U$ aggregates $d_{i}$ into
a group-level update $u_{g}$, which is added to $m_{g}$ to obtain the
coarse feature $c_{g}$:
\begin{equation}
\begin{aligned}
u_{g}=\frac{1}{|\mathcal{G}_{g}|}\sum_{i\in\mathcal{G}_{g}}f_{U}([d_{i};\xi_{i}]),\quad c_{g}=m_{g}+u_{g}.
\end{aligned}
\label{eq:analysis}
\end{equation}
Nonlinear embedding before aggregation captures residual
structure beyond the mean residual.
Both $f_{P}$ and $f_{U}$ are two-layer ReLU MLPs with
hidden width $2C$ and zero-initialized output layers, so initially $d_{i}=h_{i}-m_{g(i)}$ and $c_{g}=m_{g}$.
$d_{i}$ and $u_{g}$ are retained for decoding.

Let $\widetilde c_{g}\in\mathbb R^C$ be the projected decoder
feature and $\Delta c_{g}=\widetilde c_{g}-c_{g}$. For each voxel
$i$, let $g=g(i)$. Synthesis reuses the analysis predictor $P$:
\begin{equation}
h'_{i} = d_{i} + P(\widetilde c_{g}-u_{g},\xi_{i}).
\label{eq:synthesis}
\end{equation}
Using \cref{eq:detail,eq:analysis}, we can rewrite $h'_i$ as
\begin{equation}
\begin{aligned}
h'_{i} = h_{i} + P(m_{g}+\Delta c_{g},\xi_{i})- P(m_{g},\xi_{i}).
\end{aligned}
\label{eq:context_correction}
\end{equation}
If $\Delta c_{g}=0$, the correction vanishes, recovering
$h_{i}$ exactly before normalization and activation.

\subsubsection{Paired Connectivity Completion}
Beyond feature refinement, cross-scale interaction requires
adequate connection coverage. When the temporal kernel is narrower than its stride,
some active voxels lack direct connections, limiting their contribution to coarse features
and access to decoded context. PCC fills these
gaps through paired encoder--decoder connections.

For each uncovered voxel $i$, PCC selects a coarse parent
$\pi(i)$ from a geometrically valid local candidate set
using a predefined coordinate order. Existing active coarse
voxels are prioritized, and a new voxel is activated
only when no candidate is active. This preserves connection locality while limiting the
addition of coarse voxels.

These assignments are recorded in a sparse matrix
$R$, with $R_{i,\pi(i)}=1$ for uncovered voxels and zero
elsewhere. This parent map is shared between encoding and decoding:
\begin{equation}
\begin{aligned}
C^+=C^{\mathrm{conv}}+R^\top HW_{d},
H^+=H^{\mathrm{inv}}+R\widetilde C W_{u},
\end{aligned}
\label{eq:pcc}
\end{equation}
where $H$ and $\widetilde C$ denote encoder fine-scale
and decoder coarse-scale features.
$C^{\mathrm{conv}}$ and $H^{\mathrm{inv}}$ are the
original convolution and inverse-convolution outputs,
with $C^{\mathrm{conv}}$ zero-padded at newly added
coarse voxels.
$W_{d}$ and $W_{u}$ are learnable linear projections.
PCC thus supplements uncovered voxels and retains
the original convolutional connections.

\subsection{Reliability-Constrained Supervision}
\label{sec:rcs}

Spatiotemporal correlation weighting can discount events whose neighborhoods provide weak or misleading support. RCS limits such discounts using label-conditioned neighborhood reliability,
then redistributes a fixed weight budget within each class and contracts excessive weight variation.

For each event $e_{j}$ with label $\ell_{j}\in\{0,1\}$, RCS adjusts
its initial STC weight $b_{j}$~\cite{chen2025evuav} based on
neighborhood reliability. Within a fixed spatiotemporal window around the voxel containing $e_{j}$, we count the other active
voxels ($n_{j}$) and average their predicted target probabilities
($a_{j}$). We set $a_{j}=0$ if $n_{j}=0$.
We define neighborhood reliability as
\begin{equation}
r_{j}=\frac{n_{j}}{n_{j}+\tau}
\left[\ell_{j} a_{j}+(1-\ell_{j})(1-a_{j})\right],
\label{eq:reliability}
\end{equation}
where $\tau>0$ controls how limited support weakens
agreement with ground-truth labels.
To reduce unsupported discounts, we form candidate weights
\begin{equation}
q_{j}=b_{j}+(1-r_{j})(1-b_{j}).
\label{eq:candidate}
\end{equation}

To preserve class-wise weight budgets, let
$\mathcal J_k=\{j:\ell_j=k\}$ and
$A_k=\sum_{j\in\mathcal J_k}b_j$ for each present class.
We seek the closest allocation to the class-wise
candidate weights $\mathbf q_k$ under these budgets:
\begin{equation}
\mathbf w_k
=
\operatorname*{arg\,min}_{\mathbf z}
D_{\mathrm{GKL}}(\mathbf z\|\mathbf q_k),
\> 
\text{s.t. }\mathbf z\geq0,\> 
\mathbf 1^\top\mathbf z=A_k,
\label{eq:budget_projection}
\end{equation}
where $D_{\mathrm{GKL}}$ denotes the generalized
Kullback--Leibler divergence.
The solution rescales candidate weights while preserving
within-class ratios:
\begin{equation}
w_{j}=\frac{A_kq_{j}}{\sum_{l\in\mathcal J_{k}}q_{l}},
\qquad j\in\mathcal J_{k}.
\label{eq:budget}
\end{equation}

% To limit weight variation from uncertain reliability
% estimates, we balance fidelity to $w_{j}$ against proximity
% to the class mean $\overline w_{k}=A_{k}/|\mathcal J_{k}|$
% through a budget-constrained quadratic objective.
% Its closed-form solution is
To moderate uncertain weight variation, we minimize
the weighted sum of squared distances to $\mathbf w_k$
and the uniform allocation $\overline w_k\mathbf 1$,
with weights $1-\beta$ and $\beta$, respectively,
where $\overline w_k=A_k/|\mathcal J_k|$ and
$\beta\in[0,1]$.
The minimizer is
\begin{equation}
\widehat w_{j}=(1-\beta)w_{j}+\beta\overline w_{k}.
\label{eq:shrinkage}
\end{equation}
This preserves the class budget and scales deviations
from the mean by $1-\beta$.

The final objective combines weighted event-wise
classification with foreground overlap supervision:
\begin{equation}
\begin{aligned}
\mathcal L_{\mathrm{RCS}}
=\frac{1}{M}\sum_{j=1}^{M}
\widehat w_{j}\mathcal L_{\mathrm{BCE}}(p_{e_{j}},\ell_{j})+\lambda_{D}\mathcal L_{\mathrm{Dice}}.
\end{aligned}
\label{eq:loss}
\end{equation}
Here, $M$ is the number of input events and $p_{e_j}$ is the target
probability of the voxel containing $e_j$. $\mathcal L_{\mathrm{BCE}}$ is binary cross-entropy with fixed \(\alpha_+\) for the positive class.
$\mathcal L_{\mathrm{Dice}}$ is unweighted event-level soft Dice loss.
Weights $\widehat w_{j}$ are computed per input and detached during
backpropagation.

\section{Experiments}
\label{sec:experiments}

\subsection{Experimental Setup}
\paragraph{Datasets and evaluation metrics.} \textbf{EV-UAV}~\cite{chen2025evuav} contains 147 sequences with more than 2.3 million event-level annotations of tiny UAVs, whose average size is only $6.8\times5.4$ pixels. We adopt its official split of 99 training, 24 validation, and 24 test sequences. \textbf{FRED}~\cite{magrini2025fred} is an RGB--Event drone benchmark, from which we use only the event modality. We retain its 47 test sequences and randomly split its 184 training sequences into 148 training and 36 validation sequences. Details are provided in the supplementary material. Each sequence is divided into non-overlapping segments of up to 8\,s, yielding 2,160 training, 520 validation, and 660 test samples. Following EV-UAV~\cite{chen2025evuav}, each box annotated about every 33.3\,ms is extended over its time interval, and the events inside it are labeled as targets. Spatial coordinates are rescaled by $346/1280$. 
We report Intersection over Union (IoU) and accuracy (ACC) of target events for event-wise segmentation, together with the probability of detection ($P_d$) and false-alarm rate ($F_a$) computed in 50\,ms windows. $F_a$ is reported in units of $10^{-4}$, and the other metrics are reported in percentages. Best results are bolded and second-best results are underlined.

\paragraph{Implementation details.}
We train EviLift for 50 epochs using Adam~\cite{kingma2015adam} with a batch size of one. The initial learning rate is $10^{-3}$ and is multiplied by 0.1 every ten epochs. Checkpoints are selected by validation IoU at a prediction threshold of 0.9. We sample up to 700,000
events per EV-UAV training sequence and per FRED segment. SSN uses $\epsilon_N=10^{-3}$ and $\lambda_{\mathrm{ch}}=1$, and LCE uses $r=s_t=8$
and $n_{\max}=256$. DPCR uses $C=12$ and stride $(2,2,4)$, while PCC retains
$3\times3\times3$ convolutions 
and padding $(1,1,1)$. RCS uses a $3\times3\times5$ neighborhood,
with $\tau=2$, $\beta=0.5$, $\alpha_+=4$, and
$\lambda_D=\epsilon_D=1$.
All experiments are implemented in PyTorch on an
NVIDIA RTX 3090 GPU.

\subsection{Comparisons with State-of-the-Art Methods}
\paragraph{Results on EV-UAV.}
\cref{tab:main} compares our proposed EviLift with methods based on event count maps, spiking neural networks, grouped tokens, voxel grids, and points. EviLift achieves the best results across all four metrics.
It outperforms the best prior
method PACT~\cite{guo2026pact} by 15.59 and
2.87 points in terms of IoU and $P_d$, respectively.
While PACT propagates features along estimated velocity fields,
EviLift preserves per-voxel residuals across scales, potentially
retaining weak target details during context aggregation.
Compared with PointEvent~\cite{wu2026pointevent}, EviLift improves
ACC by 14.08 points and reduces $F_a$ by 47.0\%.
While PointEvent accumulates motion evidence through sequence
scanning, EviLift interprets feature responses using scene statistics and local
voxel counts, improving the balance between target recall and
background suppression.

\begin{table}[t]
\centering
\caption{Comparison with state-of-the-art methods on EV-UAV.}
\label{tab:main}
\begingroup\footnotesize
\renewcommand{\arraystretch}{1.10}
\setlength{\tabcolsep}{1.2pt}
\begin{tabular*}{\linewidth}{@{\extracolsep{\fill}}llrrrr@{}}
\toprule
Method & Input & IoU $\uparrow$ & ACC $\uparrow$ & $P_d$ $\uparrow$ & $F_a$ $\downarrow$ \\
\midrule
SSD~\cite{liu2016ssd} & Count maps & 25.31 & 28.56 & 26.31 & 486.63 \\
Faster R-CNN~\cite{ren2015faster} & Count maps & 26.93 & 29.68 & 27.39 & 689.68 \\
Deformable DETR~\cite{zhu2021deformable} & Count maps & 30.35 & 33.63 & 31.64 & 631.37 \\
YOLOv10-S~\cite{wang2024yolov10} & Count maps & 32.55 & 33.39 & 32.18 & 589.67 \\
EMS-YOLO~\cite{su2023emsyolo} & SNN & 36.77 & 42.92 & 50.68 & 112.36 \\
Spike-YOLO~\cite{luo2024spikeyolo} & SNN & 43.94 & 48.26 & 59.62 & 55.38 \\
GET~\cite{peng2023get} & Tokens & 40.31 & 48.91 & 60.73 & 46.35 \\
RED~\cite{perot2020red} & Voxels & 35.99 & 45.54 & 53.76 & 102.27 \\
RVT~\cite{gehrig2023recurrent} & Voxels & 43.21 & 51.38 & 60.35 & 55.68 \\
SAST~\cite{peng2024sast} & Voxels & 34.31 & 40.22 & 51.21 & 150.32 \\
KPConv~\cite{thomas2019kpconv} & Points & 48.19 & 57.28 & 68.59 & 16.32 \\
RandLA-Net~\cite{hu2020randlanet} & Points & 50.32 & 59.29 & 70.56 & 6.95 \\
COSeg~\cite{an2024coseg} & Points & 51.89 & 60.93 & 71.32 & 9.21 \\
EV-SpSegNet~\cite{chen2025evuav} & Points & 55.18 & 65.02 & 77.53 & 1.63 \\
SpTopoNet~\cite{he2026persistence} & Points & 66.62 & 74.43 & 83.36 & 1.29 \\
PointEvent~\cite{wu2026pointevent} & Points & 75.56 & \underline{81.61} & 91.75 & \underline{0.12} \\
PACT~\cite{guo2026pact} & Points & \underline{75.90} & 80.05 & \underline{91.84} & 0.76 \\
\textbf{EviLift} & Points & \textbf{91.49} & \textbf{95.69} & \textbf{94.71} & \textbf{0.06} \\
\bottomrule
\end{tabular*}
\endgroup
\end{table}

\paragraph{Results on FRED.}
In \cref{tab:fred}, EviLift exceeds COSeg~\cite{an2024coseg} by 5.33, 5.32, and 7.24 points
in IoU, ACC, and $P_d$, respectively,
while reducing $F_a$ from 0.72 to 0.12. 
These gains may stem in part from
preserving fine-scale cues that prototype-based matching can
miss.
% Preserving local distinctions may offer advantages over
% prototype-based matching for weak targets.
Corresponding gains over EV-SpSegNet~\cite{chen2025evuav}
are 6.67, 7.52, and 11.87 points, although $F_a$ increases. The gains in ACC and $P_d$ may partly reflect the effect
of reliability-constrained supervision, which limits the
downweighting of target events when their neighborhoods
provide unreliable evidence.
% Reliability-constrained supervision may recover targets
% underweighted by neighborhood predictions, with a trade-off
% in background rejection.

\begin{table}[t]
\centering
\caption{Event segmentation and detection results on FRED.}
\label{tab:fred}
\begingroup\footnotesize
\renewcommand{\arraystretch}{1.10}
\setlength{\tabcolsep}{2.5pt}
\begin{tabular*}{\linewidth}{@{\extracolsep{\fill}}lrrrr@{}}
\toprule
Method & IoU $\uparrow$ & ACC $\uparrow$ &
$P_d$ $\uparrow$ & $F_a$ $\downarrow$ \\
\midrule
RandLA-Net~\cite{hu2020randlanet}
& 77.77 & 86.77 & 76.92 & 0.34 \\
EV-SpSegNet~\cite{chen2025evuav}
& 81.70 & 89.17 & 79.61 & \textbf{0.02} \\
COSeg~\cite{an2024coseg}
& \underline{83.04} & \underline{91.37} & \underline{84.24} & 0.72 \\
\textbf{EviLift}
& \textbf{88.37} & \textbf{96.69} & \textbf{91.48} & \underline{0.12} \\
\bottomrule
\end{tabular*}
\endgroup
\end{table}

\begin{figure*}[t]
\centering
\includegraphics[width=0.75\textwidth]{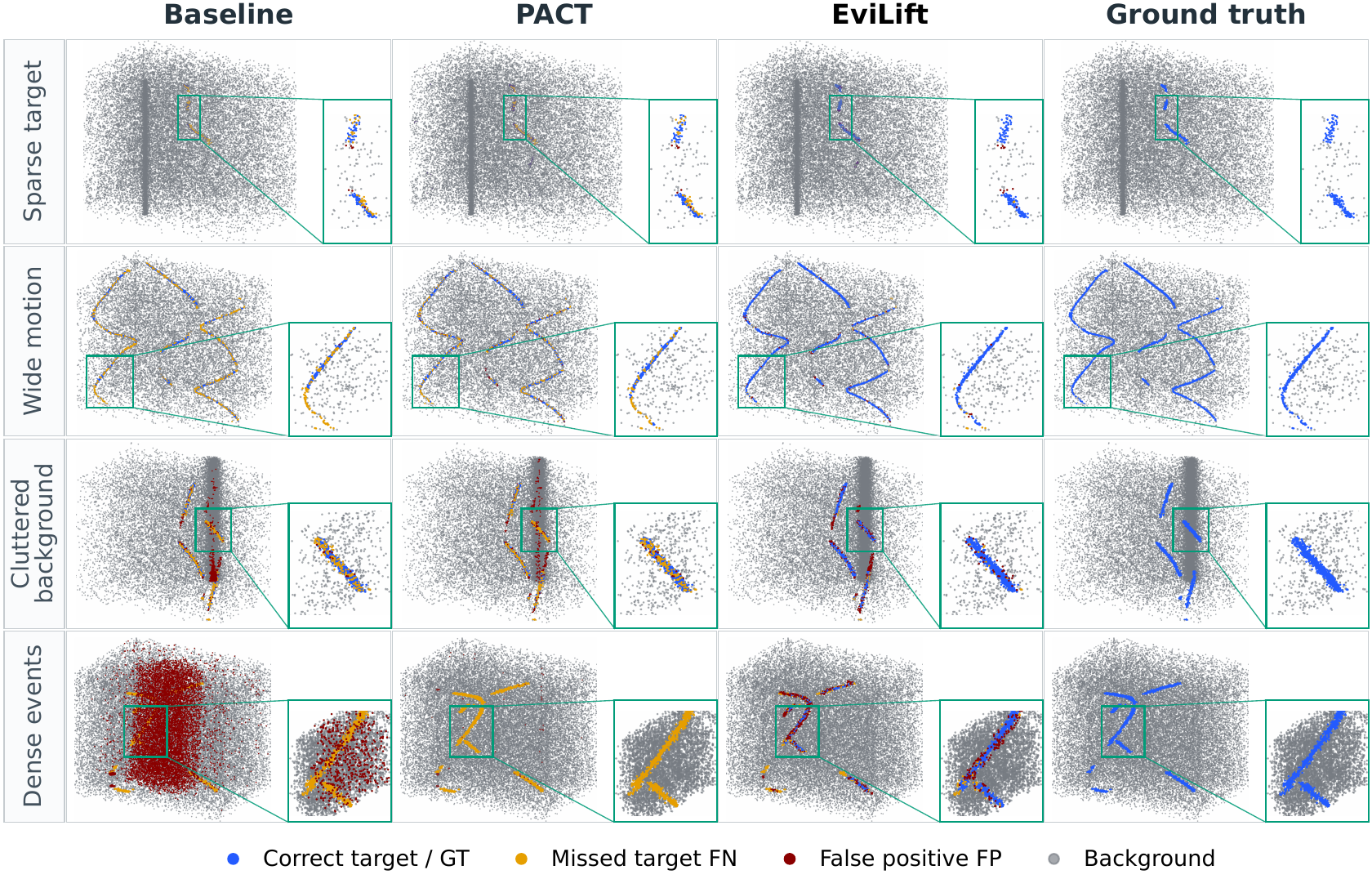}
\caption{Qualitative results of per-event predictions on EV-UAV. Green boxes indicate regions shown in the enlarged views.}
\label{fig:qualitative}
\end{figure*}

\begin{figure}[t]
\centering
\includegraphics[width=\linewidth]{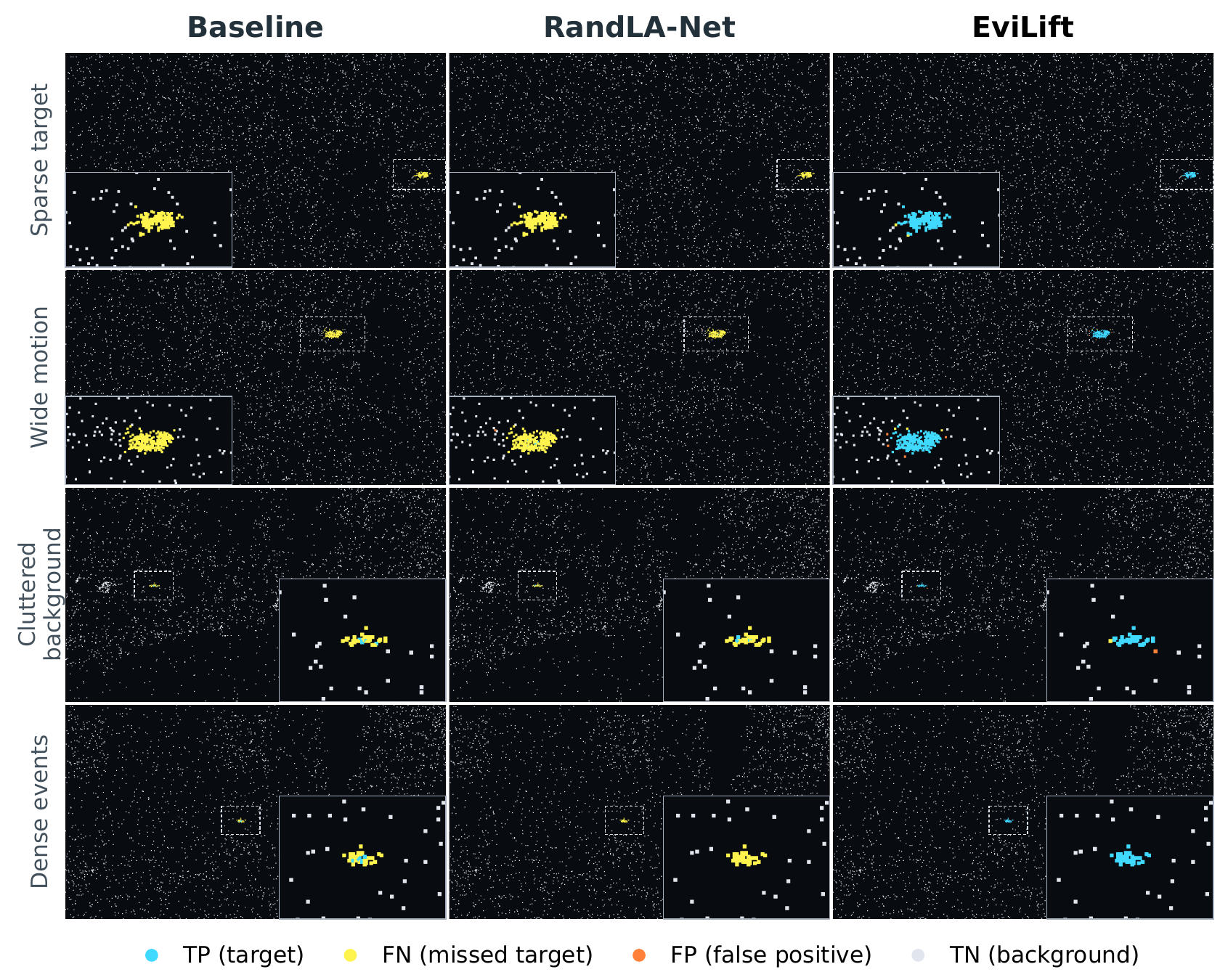}
\caption{Qualitative segmentation results on FRED.}
\label{fig:fred_qualitative}
\end{figure}

\paragraph{Qualitative results.}
Across the four scenes in \cref{fig:qualitative},
EviLift produces more complete
target trajectories and cleaner background predictions than
EV-SpSegNet~\cite{chen2025evuav} and PACT~\cite{guo2026pact}. It recovers more target events and produces fewer false
positives near structured background edges, suggesting
better discrimination between targets and background
rather than simply predicting more foreground. On FRED (\cref{fig:fred_qualitative}), EV-SpSegNet
and RandLA-Net~\cite{hu2020randlanet} miss more target events, whereas EviLift recovers a larger fraction of them, yielding better segmentations even when target events are sparse
or embedded in background clutter.

\subsection{Ablation Studies}
\paragraph{Effect of individual components.}

As shown in \cref{tab:components}, when the baseline model integrates SSN, it improves IoU by 26.62 points with a lower $F_a$, supporting the use of current-scene
statistics as the normalization reference.
Adding LCE improves IoU by 1.60 points, as it helps distinguish similar responses with different observation
support despite lower $P_d$. PCT alone achieves 78.72\% IoU and the lowest
$F_a$, suggesting that its cross-scale transport helps
suppress background responses. Combining PCT with SSN and LCE raises IoU by 6.50 points
to 89.90\%, suggesting that more informative local evidence
helps context reinforce weak targets without
obscuring their differences from nearby background. Finally, RCS further improves IoU, ACC, and $P_d$ by limiting the downweighting of target events
with unreliable neighborhood predictions, although $F_a$ increases.

\begin{table}[t]
\centering
\caption{Component ablation on EV-UAV.}
\label{tab:components}
\begingroup\footnotesize
\renewcommand{\arraystretch}{1.10}
\setlength{\tabcolsep}{2.5pt}
\begin{tabular*}{\linewidth}{@{\extracolsep{\fill}}ccccrrrr@{}}
\toprule
SSN & LCE & PCT & RCS & IoU $\uparrow$ & ACC $\uparrow$ & $P_d$ $\uparrow$ & $F_a$ $\downarrow$ \\
\midrule
-- & -- & -- & -- & 55.18 & 65.02 & 77.53 & 1.63 \\
$\checkmark$ & -- & -- & -- & 81.80 & 85.18 & 91.28 & 0.05 \\
$\checkmark$ & $\checkmark$ & -- & -- & 83.40 & 87.46 & 89.15 & 0.05 \\
-- & -- & $\checkmark$ & -- & 78.72 & 79.58 & 82.13 & \textbf{0.01} \\
$\checkmark$ & $\checkmark$ & $\checkmark$ & -- & \underline{89.90} & \underline{94.35} & \underline{92.50} & \underline{0.04} \\
$\checkmark$ & $\checkmark$ & $\checkmark$ & $\checkmark$ & \textbf{91.49} & \textbf{95.69} & \textbf{94.71} & 0.06 \\
\bottomrule
\end{tabular*}
\endgroup
\end{table}

\begin{table}[t]
\centering
\caption{Normalization comparison. GN uses 4, 8, and 8 groups for widths 12, 24, and 48. Decoder-layer statistics (averaged over 24 test files): TS/BS, target/background ReLU pass rates; \(D^2\), class mean separation relative to within-class variation.}
\label{tab:norm}
\begingroup\footnotesize
\renewcommand{\arraystretch}{1.10}
\setlength{\tabcolsep}{2pt}
\begin{tabular*}{\linewidth}{@{\extracolsep{\fill}}lrrrrrrr@{}}
\toprule
& \multicolumn{4}{c}{Performance}
& \multicolumn{3}{c}{Representation} \\
\cmidrule(lr){2-5}\cmidrule(l){6-8}
Norm. & IoU $\uparrow$ & ACC $\uparrow$
& $P_d$ $\uparrow$ & $F_a$ $\downarrow$
& TS $\uparrow$ & BS $\downarrow$ & $D^2$ $\uparrow$ \\
\midrule
BN & 55.18 & 65.02 & 77.53 & 1.63
   & \underline{74.7} & 14.7 & 1.075 \\
LN & \underline{78.39} & 81.68 & 88.87 & \textbf{0.04}
   & 30.8 & 18.2 & \underline{1.668} \\
GN & 65.10 & 70.87 & 85.62 & 0.10
   & 28.0 & \textbf{3.8} & 0.652 \\
IN & 74.08 & \underline{85.14} & \textbf{91.34} & 0.06
   & 45.6 & 13.2 & 0.716 \\
\textbf{SSN}
   & \textbf{81.80} & \textbf{85.18} & \underline{91.28} & \underline{0.05}
   & \textbf{83.9} & \underline{7.0} & \textbf{1.936} \\
\bottomrule
\end{tabular*}
\endgroup
\end{table}

\begin{figure}[t]
\centering
\includegraphics[width=\linewidth]{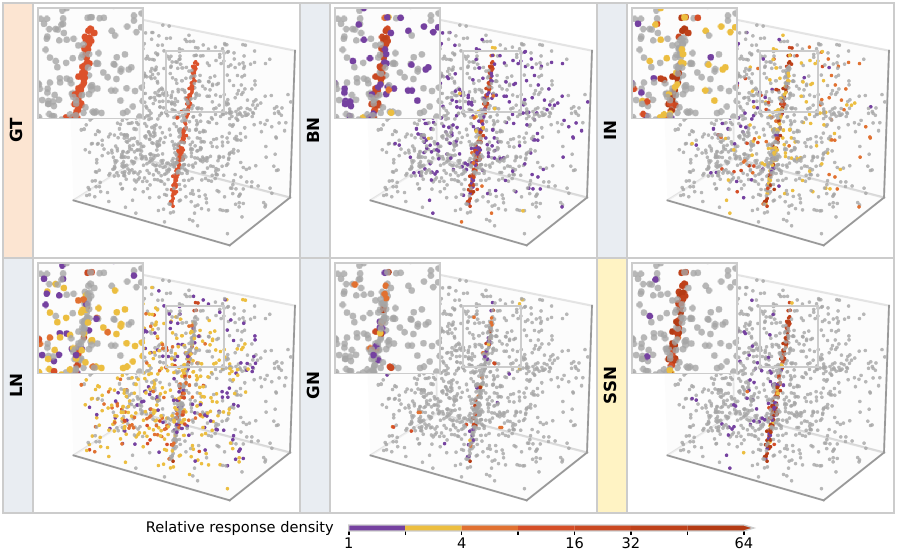}
\caption{Qualitative comparison of decoder responses. Higher values indicate stronger support for the target class. Gray marks below-average responses. Insets show zoomed views.}
\label{fig:normalization_responses}
\end{figure}

\paragraph{Effect of SSN.}
\cref{tab:norm} compares Layer Normalization
(LN)~\cite{ba2016ln}, Group Normalization
(GN)~\cite{wu2018gn}, and Instance Normalization
(IN)~\cite{ulyanov2016in} with BN and SSN on the baseline. SSN achieves the highest IoU at 81.80\%, outperforming BN by 26.62 percentage points. \cref{fig:normalization_responses} visualizes the spatial
distribution of decoder responses, showing that SSN's responses concentrate along the target events,
while other methods exhibit more background responses
or missing target responses.
These gains may stem from using a shared current-scene
reference, as BN's running statistics can mismatch the
scene, while LN, GN, and IN may eliminate informative response
differences.
SSN achieves the highest ReLU pass rate for target events
and the greatest feature separability, indicating that
stronger target response support does not compromise
target--background separation.

\paragraph{Effect of LCE.}
\cref{tab:lce_pct} shows IoU drops of 1.93 points
without LCE and 2.41 points with local counts shuffled
across locations. These results suggest that LCE benefits from spatially aligned
count information rather than count statistics alone. The neighborhood-radius ablation is provided in the
supplementary material.

\begin{table}[t]
\centering
\caption{Ablation of LCE and PCT on EV-UAV. Larger temporal kernels are evaluated without PCC.}
\label{tab:lce_pct}
\begingroup\footnotesize
\renewcommand{\arraystretch}{1.10}
\setlength{\tabcolsep}{2.5pt}
\begin{tabular*}{\linewidth}{@{\extracolsep{\fill}}lrrrr@{}}
\toprule
Configuration & IoU $\uparrow$ & ACC $\uparrow$ & $P_d$ $\uparrow$ & $F_a$ $\downarrow$ \\
\midrule
w/o LCE & 89.56 & 93.62 & 93.31 & 0.06 \\
Local count shuffling & 89.08 & 92.64 & 93.23 & 0.06 \\
\midrule
w/o DPCR & 87.40 & 91.64 & 94.51 & 0.08 \\
Decoder concatenation & 89.92 & 95.08 & \underline{94.82} & 0.06 \\
w/o coarse update & \underline{91.10} & 95.20 & 94.63 & 0.07 \\
\midrule
w/o PCC & 87.45 & 93.26 & 93.86 & 0.08 \\
Encoder-only PCC & 88.88  & 95.17 & 94.51 & 0.08 \\
Decoder-only PCC & 89.60 & 93.34 & 93.65 & \underline{0.06} \\
Temporal kernel 4 & 90.27 & 94.77 & 93.38 & 0.07 \\
Temporal kernel 5 & 90.04 & \underline{95.52} & \textbf{94.95} & 0.09 \\
\midrule
Full model & \textbf{91.49} & \textbf{95.69} & 94.71 & \textbf{0.06} \\
\bottomrule
\end{tabular*}
\endgroup
\end{table}

\paragraph{Effect of PCT.}
\cref{tab:lce_pct} reports ablation results for DPCR and PCC. 
For DPCR, adding DPCR improves IoU by 4.09 percentage points,
while Decoder concatenation, which replaces paired synthesis with concatenation and
MLP fusion, lowers IoU
by 1.57 points.
These results support matching detail representations with
reconstruction to integrate coarse-scale context
while retaining local distinctions.
The coarse update further improves performance.
For PCC, Encoder-only PCC and Decoder-only PCC both
outperform w/o PCC but remain 2.61 and 1.89 IoU
points below EviLift, respectively.
This suggests that previously uncovered locations benefit
from both contributing to coarse context and receiving
contextual feedback.
Without PCC, enlarging the temporal kernels of the
corresponding downsampling and inverse convolutions to
4 or 5 yields 90.27\% and
90.04\% IoU. Both fall below the full model's 91.49\%, suggesting
that the benefit of PCC extends beyond wider coverage
to how information is exchanged across scales.

\paragraph{Effect of RCS.}
In \cref{tab:loss}, replacing STC with class-weighted
BCE and then adding Dice progressively
improves IoU.
RCS further improves IoU over BCE + Dice by 0.41 points
and reduces $F_a$ from 0.0660 to 0.0636, supporting
event weighting beyond class balancing and overlap
supervision.
Focal achieves the lowest $F_a$ but misses
many targets.
Removing reliability recovery lowers IoU by 1.92 points,
suggesting that unreliable neighborhood predictions
should not excessively downweight events.
Without shrinkage, both IoU and ACC decline, supporting
constraints on within-class weight differences for
better overall segmentation.
w/o Dice reduces IoU by 1.04, revealing the complementarity of overlap supervision and event-level weighting.

\begin{table}
\centering
\caption{Comparison of losses and ablation of RCS components.}
\label{tab:loss}
\begingroup\footnotesize
\renewcommand{\arraystretch}{1.10}
\setlength{\tabcolsep}{2.5pt}
\begin{tabular*}{\linewidth}{@{\extracolsep{\fill}}lrrrr@{}}
\toprule
Loss & IoU $\uparrow$ & ACC $\uparrow$ & $P_d$ $\uparrow$ & $F_a$ $\downarrow$ \\
\midrule
STC & 89.90 & 94.35 & 92.50 & \underline{0.04} \\
Class-weighted BCE & 90.09 & 92.88 & 92.06 & 0.04 \\
BCE + Dice & \underline{91.08} & \underline{95.32} & 93.59 & 0.07 \\
Focal & 34.53 & 35.28 & 36.53 & \textbf{0.01} \\
\midrule
RCS w/o reliability recovery & 89.57 & 94.92 & 93.65 & 0.06 \\
RCS w/o shrinkage & 91.06 & 95.09 & \textbf{94.91} & 0.06 \\
RCS w/o Dice & 90.45 & 94.36 & 93.00 & 0.06 \\
RCS & \textbf{91.49} & \textbf{95.69} & \underline{94.71} & 0.06 \\
\bottomrule
\end{tabular*}
\endgroup
\end{table}

\section{Conclusion}
\label{sec:conclusion}
In this paper, we observe that spatiotemporal coherence alone cannot reliably distinguish tiny target events from background activity. Motivated by this observation, we propose EviLift, which lifts per-event evidence for reliable event-wise segmentation. 
SSN and LCE contextualize event features with scene-level statistics and local observation support. PCT preserves fine-scale residuals and completes missing cross-scale connections, while RCS redistributes supervision weights according to neighborhood reliability within fixed class-wise budgets. Experiments on EV-UAV and FRED show that EviLift significantly outperforms compared methods, with large gains under weak target support and high background activity on EV-UAV. In the future, we will explore EviLift’s generalization to other tiny object categories and more diverse observation conditions.

\section*{LLM Usage Statement}
We used OpenAI ChatGPT and Codex to assist with language editing, manuscript restructuring, citation checking, and refining code, experimental analysis, and figures. ChatGPT was also used to obtain reviewer-style feedback on the manuscript. For research ideas, claims, and conclusions, these tools were used only to refine author-developed content. No AI tools were used for data creation or annotation. The authors take full responsibility for all submitted content, regardless of any LLM or AI-tool use.

{
    \small
    \bibliographystyle{ieeenat_fullname}
    \bibliography{main}

\begin{thebibliography}{62}
\providecommand{\natexlab}[1]{#1}
\providecommand{\url}[1]{\texttt{#1}}
\expandafter\ifx\csname urlstyle\endcsname\relax
  \providecommand{\doi}[1]{doi: #1}\else
  \providecommand{\doi}{doi: \begingroup \urlstyle{rm}\Url}\fi

\bibitem[Alonso and Murillo(2019)]{alonso2019evsegnet}
I{\~n}igo Alonso and Ana~C. Murillo.
\newblock {EV-SegNet}: Semantic segmentation for event-based cameras.
\newblock In \emph{Proceedings of the IEEE/CVF Conference on Computer Vision and Pattern Recognition Workshops}, pages 1624--1633, 2019.

\bibitem[An et~al.(2024)An, Sun, Liu, Liu, Wu, Wang, Van~Gool, and Belongie]{an2024coseg}
Zhaochong An, Guolei Sun, Yun Liu, Fayao Liu, Zongwei Wu, Dan Wang, Luc Van~Gool, and Serge Belongie.
\newblock Rethinking few-shot {3D} point cloud semantic segmentation.
\newblock In \emph{Proceedings of the IEEE/CVF Conference on Computer Vision and Pattern Recognition}, pages 3996--4006, 2024.

\bibitem[Ba et~al.(2016)Ba, Kiros, and Hinton]{ba2016ln}
Jimmy~Lei Ba, Jamie~Ryan Kiros, and Geoffrey~E. Hinton.
\newblock Layer normalization, 2016.
\newblock arXiv preprint arXiv:1607.06450.

\bibitem[Bolten et~al.(2023)Bolten, Pohle-Fr{\"o}hlich, and T{\"o}nnies]{bolten2023semantic}
Tobias Bolten, Regina Pohle-Fr{\"o}hlich, and Klaus~D. T{\"o}nnies.
\newblock Semantic segmentation on neuromorphic vision sensor event-streams using {PointNet++} and {UNet} based processing approaches.
\newblock In \emph{Proceedings of the 18th International Joint Conference on Computer Vision, Imaging and Computer Graphics Theory and Applications}, pages 168--178. SciTePress, 2023.

\bibitem[Chen et~al.(2025)Chen, Xiao, Dai, He, Li, and An]{chen2025evuav}
Nuo Chen, Chao Xiao, Yimian Dai, Shiman He, Miao Li, and Wei An.
\newblock Event-based tiny object detection: A benchmark dataset and baseline.
\newblock In \emph{Proceedings of the IEEE/CVF International Conference on Computer Vision}, pages 7209--7218, 2025.

\bibitem[Cheng et~al.(2022)Cheng, Misra, Schwing, Kirillov, and Girdhar]{cheng2022mask2former}
Bowen Cheng, Ishan Misra, Alexander~G. Schwing, Alexander Kirillov, and Rohit Girdhar.
\newblock Masked-attention mask transformer for universal image segmentation.
\newblock In \emph{Proceedings of the IEEE/CVF Conference on Computer Vision and Pattern Recognition}, pages 1290--1299, 2022.

\bibitem[Cheng et~al.(2023)Cheng, Yuan, Yao, Yan, Zeng, Xie, and Han]{cheng2023towards}
Gong Cheng, Xiang Yuan, Xiwen Yao, Kebing Yan, Qinghua Zeng, Xingxing Xie, and Junwei Han.
\newblock Towards large-scale small object detection: Survey and benchmarks.
\newblock \emph{IEEE Transactions on Pattern Analysis and Machine Intelligence}, 45\penalty0 (11):\penalty0 13467--13488, 2023.

\bibitem[Choy et~al.(2019)Choy, Gwak, and Savarese]{choy20194d}
Christopher Choy, JunYoung Gwak, and Silvio Savarese.
\newblock {4D} spatio-temporal {ConvNets}: Minkowski convolutional neural networks.
\newblock In \emph{Proceedings of the IEEE/CVF Conference on Computer Vision and Pattern Recognition}, pages 3075--3084, 2019.

\bibitem[Gallego et~al.(2022)Gallego, Delbr{\"u}ck, Orchard, Bartolozzi, Taba, Censi, Leutenegger, Davison, Conradt, Daniilidis, and Scaramuzza]{gallego2022survey}
Guillermo Gallego, Tobi Delbr{\"u}ck, Garrick Orchard, Chiara Bartolozzi, Brian Taba, Andrea Censi, Stefan Leutenegger, Andrew~J. Davison, J{\"o}rg Conradt, Kostas Daniilidis, and Davide Scaramuzza.
\newblock Event-based vision: A survey.
\newblock \emph{IEEE Transactions on Pattern Analysis and Machine Intelligence}, 44\penalty0 (1):\penalty0 154--180, 2022.

\bibitem[Gehrig and Scaramuzza(2024)]{gehrig2024low}
Daniel Gehrig and Davide Scaramuzza.
\newblock Low-latency automotive vision with event cameras.
\newblock \emph{Nature}, 629\penalty0 (8014):\penalty0 1034--1040, 2024.

\bibitem[Gehrig and Scaramuzza(2023)]{gehrig2023recurrent}
Mathias Gehrig and Davide Scaramuzza.
\newblock Recurrent vision transformers for object detection with event cameras.
\newblock In \emph{Proceedings of the IEEE/CVF Conference on Computer Vision and Pattern Recognition}, pages 13884--13893, 2023.

\bibitem[Gra{\c{c}}a et~al.(2023)Gra{\c{c}}a, McReynolds, and Delbruck]{graca2023shining}
Rui Gra{\c{c}}a, Brian McReynolds, and Tobi Delbruck.
\newblock Shining light on the {DVS} pixel: A tutorial and discussion about biasing and optimization.
\newblock In \emph{Proceedings of the IEEE/CVF Conference on Computer Vision and Pattern Recognition Workshops}, pages 4045--4053, 2023.

\bibitem[Graham et~al.(2018)Graham, Engelcke, and van~der Maaten]{graham2018submanifold}
Benjamin Graham, Martin Engelcke, and Laurens van~der Maaten.
\newblock {3D} semantic segmentation with submanifold sparse convolutional networks.
\newblock In \emph{Proceedings of the IEEE/CVF Conference on Computer Vision and Pattern Recognition}, pages 9224--9232, 2018.

\bibitem[Guo et~al.(2026)Guo, Cai, and Quan]{guo2026pact}
Wen Guo, Fulong Cai, and Wuzhou Quan.
\newblock Following the flow: Advection-consistent modeling for event-based small object detection.
\newblock In \emph{Computer Vision -- ECCV 2026}, pages 437--454. Springer, 2026.

\bibitem[He et~al.(2026)He, Chen, Ying, Luo, Shi, Lin, and Li]{he2026persistence}
Shiman He, Nuo Chen, Xinyi Ying, Yihang Luo, Yangsi Shi, Zaiping Lin, and Miao Li.
\newblock Towards persistence: Learning topological constraints for event-based small object detection.
\newblock In \emph{Proceedings of the IEEE/CVF Conference on Computer Vision and Pattern Recognition}, pages 22291--22300, 2026.

\bibitem[Hu et~al.(2020)Hu, Yang, Xie, Rosa, Guo, Wang, Trigoni, and Markham]{hu2020randlanet}
Qingyong Hu, Bo Yang, Linhai Xie, Stefano Rosa, Yulan Guo, Zhihua Wang, Niki Trigoni, and Andrew Markham.
\newblock {RandLA-Net}: Efficient semantic segmentation of large-scale point clouds.
\newblock In \emph{Proceedings of the IEEE/CVF Conference on Computer Vision and Pattern Recognition}, pages 11108--11117, 2020.

\bibitem[Huang et~al.(2024)Huang, Li, Chen, Wang, Zhao, and Xu]{huang2024antiuav410}
Bo Huang, Jianan Li, Junjie Chen, Gang Wang, Jian Zhao, and Tingfa Xu.
\newblock {Anti-UAV410}: A thermal infrared benchmark and customized scheme for tracking drones in the wild.
\newblock \emph{IEEE Transactions on Pattern Analysis and Machine Intelligence}, 46\penalty0 (5):\penalty0 2852--2865, 2024.

\bibitem[Iaboni et~al.(2022)Iaboni, Lobo, Choi, and Abichandani]{iaboni2022event}
Craig Iaboni, Deepan Lobo, Ji-Won Choi, and Pramod Abichandani.
\newblock Event-based motion capture system for online multi-quadrotor localization and tracking.
\newblock \emph{Sensors}, 22\penalty0 (9):\penalty0 3240, 2022.

\bibitem[Jain et~al.(2023)Jain, Li, Chiu, Hassani, Orlov, and Shi]{jain2023oneformer}
Jitesh Jain, Jiachen Li, Mang~Tik Chiu, Ali Hassani, Nikita Orlov, and Humphrey Shi.
\newblock {OneFormer}: One transformer to rule universal image segmentation.
\newblock In \emph{Proceedings of the IEEE/CVF Conference on Computer Vision and Pattern Recognition}, pages 2989--2998, 2023.

\bibitem[Kim et~al.(2024)Kim, Lee, Choe, and Shim]{kim2024weakly}
Dongseob Kim, Seungho Lee, Junsuk Choe, and Hyunjung Shim.
\newblock Weakly supervised semantic segmentation for driving scenes.
\newblock In \emph{Proceedings of the AAAI Conference on Artificial Intelligence}, pages 2741--2749, 2024.

\bibitem[Kingma and Ba(2015)]{kingma2015adam}
Diederik~P. Kingma and Jimmy Ba.
\newblock Adam: A method for stochastic optimization.
\newblock In \emph{International Conference on Learning Representations}, 2015.

\bibitem[Lai et~al.(2022)Lai, Liu, Jiang, Wang, Zhao, Liu, Qi, and Jia]{lai2022stratified}
Xin Lai, Jianhui Liu, Li Jiang, Liwei Wang, Hengshuang Zhao, Shu Liu, Xiaojuan Qi, and Jiaya Jia.
\newblock Stratified transformer for {3D} point cloud segmentation.
\newblock In \emph{Proceedings of the IEEE/CVF Conference on Computer Vision and Pattern Recognition}, pages 8500--8509, 2022.

\bibitem[Lai et~al.(2023)Lai, Chen, Lu, Liu, and Jia]{lai2023sphereformer}
Xin Lai, Yukang Chen, Fanbin Lu, Jianhui Liu, and Jiaya Jia.
\newblock Spherical transformer for {LiDAR}-based {3D} recognition.
\newblock In \emph{Proceedings of the IEEE/CVF Conference on Computer Vision and Pattern Recognition}, pages 17545--17555, 2023.

\bibitem[Li et~al.(2023{\natexlab{a}})Li, Xiao, Wang, Wang, Lin, Li, An, and Guo]{li2023dnanet}
Boyang Li, Chao Xiao, Longguang Wang, Yingqian Wang, Zaiping Lin, Miao Li, Wei An, and Yulan Guo.
\newblock Dense nested attention network for infrared small target detection.
\newblock \emph{IEEE Transactions on Image Processing}, 32:\penalty0 1745--1758, 2023{\natexlab{a}}.

\bibitem[Li et~al.(2026)Li, Dai, Li, Yao, Jiang, and Zheng]{li2026dyfclt}
Chaolang Li, Pengwen Dai, Jingyu Li, Siyuan Yao, Yuchen Jiang, and Zhuoran Zheng.
\newblock {DyFCLT}: Dynamic frequency-decoupled cross-modal learning transformer for multimodal tiny object detection.
\newblock In \emph{Proceedings of the IEEE/CVF Conference on Computer Vision and Pattern Recognition}, pages 11313--11323, 2026.

\bibitem[Li et~al.(2023{\natexlab{b}})Li, Zhang, Xu, Liu, Zhang, Ni, and Shum]{li2023maskdino}
Feng Li, Hao Zhang, Huaizhe Xu, Shilong Liu, Lei Zhang, Lionel~M. Ni, and Heung-Yeung Shum.
\newblock {Mask DINO}: Towards a unified transformer-based framework for object detection and segmentation.
\newblock In \emph{Proceedings of the IEEE/CVF Conference on Computer Vision and Pattern Recognition}, pages 3041--3050, 2023{\natexlab{b}}.

\bibitem[Li et~al.(2024)Li, Wang, Yuan, Li, Weng, Peng, Zhang, Xiong, and Sun]{li2024eventlowlight}
Hebei Li, Jin Wang, Jiahui Yuan, Yue Li, Wenming Weng, Yansong Peng, Yueyi Zhang, Zhiwei Xiong, and Xiaoyan Sun.
\newblock Event-assisted low-light video object segmentation.
\newblock In \emph{Proceedings of the IEEE/CVF Conference on Computer Vision and Pattern Recognition (CVPR)}, pages 3250--3259, 2024.

\bibitem[Liu et~al.(2016)Liu, Anguelov, Erhan, Szegedy, Reed, Fu, and Berg]{liu2016ssd}
Wei Liu, Dragomir Anguelov, Dumitru Erhan, Christian Szegedy, Scott Reed, Cheng-Yang Fu, and Alexander~C. Berg.
\newblock {SSD}: Single shot multibox detector.
\newblock In \emph{Proceedings of the European Conference on Computer Vision}, pages 21--37, 2016.

\bibitem[Luo et~al.(2024)Luo, Yao, Chou, Xu, and Li]{luo2024spikeyolo}
Xinhao Luo, Man Yao, Yuhong Chou, Bo Xu, and Guoqi Li.
\newblock Integer-valued training and spike-driven inference spiking neural network for high-performance and energy-efficient object detection.
\newblock In \emph{Proceedings of the European Conference on Computer Vision}, pages 253--272, 2024.

\bibitem[Magrini et~al.(2025{\natexlab{a}})Magrini, Becattini, Colombo, and Pala]{magrini2025evflying}
Gabriele Magrini, Federico Becattini, Giovanni Colombo, and Pietro Pala.
\newblock {EV-Flying}: An event-based dataset for in-the-wild recognition of flying objects.
\newblock In \emph{Proceedings of the IEEE/CVF Conference on Computer Vision and Pattern Recognition (CVPR) Workshops}, pages 4986--4994, 2025{\natexlab{a}}.

\bibitem[Magrini et~al.(2025{\natexlab{b}})Magrini, Marini, Becattini, Berlincioni, Biondi, Pala, and Del~Bimbo]{magrini2025fred}
Gabriele Magrini, Niccol{\`o} Marini, Federico Becattini, Lorenzo Berlincioni, Niccol{\`o} Biondi, Pietro Pala, and Alberto Del~Bimbo.
\newblock {FRED}: The {Florence} {RGB-Event} drone dataset.
\newblock In \emph{Proceedings of the 33rd ACM International Conference on Multimedia}, pages 13170--13176, 2025{\natexlab{b}}.

\bibitem[Mitrokhin et~al.(2020)Mitrokhin, Hua, Ferm{\"u}ller, and Aloimonos]{mitrokhin2020event}
Anton Mitrokhin, Zhiyuan Hua, Cornelia Ferm{\"u}ller, and Yiannis Aloimonos.
\newblock Learning visual motion segmentation using event surfaces.
\newblock In \emph{Proceedings of the IEEE/CVF Conference on Computer Vision and Pattern Recognition}, pages 14414--14423, 2020.

\bibitem[Peng et~al.(2023)Peng, Zhang, Xiong, Sun, and Wu]{peng2023get}
Yansong Peng, Yueyi Zhang, Zhiwei Xiong, Xiaoyan Sun, and Feng Wu.
\newblock {GET}: Group event transformer for event-based vision.
\newblock In \emph{Proceedings of the IEEE/CVF International Conference on Computer Vision}, pages 6038--6048, 2023.

\bibitem[Peng et~al.(2024)Peng, Li, Zhang, Sun, and Wu]{peng2024sast}
Yansong Peng, Hebei Li, Yueyi Zhang, Xiaoyan Sun, and Feng Wu.
\newblock Scene adaptive sparse transformer for event-based object detection.
\newblock In \emph{Proceedings of the IEEE/CVF Conference on Computer Vision and Pattern Recognition}, pages 16794--16804, 2024.

\bibitem[Perot et~al.(2020)Perot, de~Tournemire, Nitti, Masci, and Sironi]{perot2020red}
Etienne Perot, Pierre de Tournemire, Davide Nitti, Jonathan Masci, and Amos Sironi.
\newblock Learning to detect objects with a 1 megapixel event camera.
\newblock In \emph{Advances in Neural Information Processing Systems}, pages 16639--16652, 2020.

\bibitem[Ren et~al.(2015)Ren, He, Girshick, and Sun]{ren2015faster}
Shaoqing Ren, Kaiming He, Ross Girshick, and Jian Sun.
\newblock Faster {R-CNN}: Towards real-time object detection with region proposal networks.
\newblock In \emph{Advances in Neural Information Processing Systems}, pages 91--99, 2015.

\bibitem[Robert et~al.(2023)Robert, Raguet, and Landrieu]{robert2023superpoint}
Damien Robert, Hugo Raguet, and Lo{\"i}c Landrieu.
\newblock Efficient {3D} semantic segmentation with superpoint transformer.
\newblock In \emph{Proceedings of the IEEE/CVF International Conference on Computer Vision}, pages 17195--17204, 2023.

\bibitem[Su et~al.(2023)Su, Chou, Hu, Li, Mei, Zhang, and Li]{su2023emsyolo}
Qiaoyi Su, Yuhong Chou, Yifan Hu, Jianing Li, Shijie Mei, Ziyang Zhang, and Guoqi Li.
\newblock Deep directly-trained spiking neural networks for object detection.
\newblock In \emph{Proceedings of the IEEE/CVF International Conference on Computer Vision}, pages 6555--6565, 2023.

\bibitem[Sun et~al.(2025)Sun, Wang, Li, Yang, Lin, Cao, and Zhang]{sun2025set}
Huixin Sun, Runqi Wang, Yanjing Li, Linlin Yang, Shaohui Lin, Xianbin Cao, and Baochang Zhang.
\newblock {SET}: Spectral enhancement for tiny object detection.
\newblock In \emph{Proceedings of the IEEE/CVF Conference on Computer Vision and Pattern Recognition}, pages 4713--4723, 2025.

\bibitem[Sun and Yan(2025)]{sun2025fastadapter}
Shuofeng Sun and Haibin Yan.
\newblock Mitigating geometric degradation in fast downsampling via {FastAdapter} for point cloud segmentation.
\newblock In \emph{Proceedings of the IEEE/CVF International Conference on Computer Vision}, pages 25983--25992, 2025.

\bibitem[Sun et~al.(2022)Sun, Messikommer, Gehrig, and Scaramuzza]{sun2022ess}
Zhaoning Sun, Nico Messikommer, Daniel Gehrig, and Davide Scaramuzza.
\newblock {ESS}: Learning event-based semantic segmentation from still images.
\newblock In \emph{Computer Vision -- ECCV 2022}, pages 341--357, 2022.

\bibitem[Sweldens(1996)]{sweldens1996lifting}
Wim Sweldens.
\newblock The lifting scheme: A custom-design construction of biorthogonal wavelets.
\newblock \emph{Applied and Computational Harmonic Analysis}, 3\penalty0 (2):\penalty0 186--200, 1996.

\bibitem[Tang et~al.(2020)Tang, Liu, Zhao, Lin, Lin, Wang, and Han]{tang2020spvnas}
Haotian Tang, Zhijian Liu, Shengyu Zhao, Yujun Lin, Ji Lin, Hanrui Wang, and Song Han.
\newblock Searching efficient {3D} architectures with sparse point-voxel convolution.
\newblock In \emph{Computer Vision -- ECCV 2020}, pages 685--702, 2020.

\bibitem[Thomas et~al.(2019)Thomas, Qi, Deschaud, Marcotegui, Goulette, and Guibas]{thomas2019kpconv}
Hugues Thomas, Charles~R. Qi, Jean-Emmanuel Deschaud, Beatriz Marcotegui, Fran{\c{c}}ois Goulette, and Leonidas~J. Guibas.
\newblock {KPConv}: Flexible and deformable convolution for point clouds.
\newblock In \emph{Proceedings of the IEEE/CVF International Conference on Computer Vision}, pages 6411--6420, 2019.

\bibitem[Ulyanov et~al.(2016)Ulyanov, Vedaldi, and Lempitsky]{ulyanov2016in}
Dmitry Ulyanov, Andrea Vedaldi, and Victor Lempitsky.
\newblock Instance normalization: The missing ingredient for fast stylization, 2016.
\newblock arXiv preprint arXiv:1607.08022.

\bibitem[Varga et~al.(2022)Varga, Kiefer, Messmer, and Zell]{varga2022seadronessee}
Leon~Amadeus Varga, Benjamin Kiefer, Martin Messmer, and Andreas Zell.
\newblock {SeaDronesSee}: A maritime benchmark for detecting humans in open water.
\newblock In \emph{Proceedings of the IEEE/CVF Winter Conference on Applications of Computer Vision}, pages 2260--2270, 2022.

\bibitem[\v{Z}ust et~al.(2023)\v{Z}ust, Per\v{s}, and Kristan]{zust2023lars}
Lojze \v{Z}ust, Janez Per\v{s}, and Matej Kristan.
\newblock {LaRS}: A diverse panoptic maritime obstacle detection dataset and benchmark.
\newblock In \emph{Proceedings of the IEEE/CVF International Conference on Computer Vision}, pages 20304--20314, 2023.

\bibitem[Wang et~al.(2024{\natexlab{a}})Wang, Chen, Liu, Chen, Lin, Han, and Ding]{wang2024yolov10}
Ao Wang, Hui Chen, Lihao Liu, Kai Chen, Zijia Lin, Jungong Han, and Guiguang Ding.
\newblock {YOLOv10}: Real-time end-to-end object detection.
\newblock In \emph{Advances in Neural Information Processing Systems}, pages 107984--108011, 2024{\natexlab{a}}.

\bibitem[Wang et~al.(2021)Wang, Sun, Cheng, Jiang, Deng, Zhao, Liu, Mu, Tan, Wang, Liu, and Xiao]{wang2021hrnet}
Jingdong Wang, Ke Sun, Tianheng Cheng, Borui Jiang, Chaorui Deng, Yang Zhao, Dong Liu, Yadong Mu, Mingkui Tan, Xinggang Wang, Wenyu Liu, and Bin Xiao.
\newblock Deep high-resolution representation learning for visual recognition.
\newblock \emph{IEEE Transactions on Pattern Analysis and Machine Intelligence}, 43\penalty0 (10):\penalty0 3349--3364, 2021.

\bibitem[Wang et~al.(2024{\natexlab{b}})Wang, Li, Zhu, Zhang, Chen, Li, Wang, Tian, and Wu]{wang2024visevent}
Xiao Wang, Jianing Li, Lin Zhu, Zhipeng Zhang, Zhe Chen, Xin Li, Yaowei Wang, Yonghong Tian, and Feng Wu.
\newblock {VisEvent}: Reliable object tracking via collaboration of frame and event flows.
\newblock \emph{IEEE Transactions on Cybernetics}, 54\penalty0 (3):\penalty0 1997--2010, 2024{\natexlab{b}}.

\bibitem[Wu et~al.(2023)Wu, Hong, and Chanussot]{wu2023uiunet}
Xin Wu, Danfeng Hong, and Jocelyn Chanussot.
\newblock {UIU-Net}: {U-Net} in {U-Net} for infrared small object detection.
\newblock \emph{IEEE Transactions on Image Processing}, 32:\penalty0 364--376, 2023.

\bibitem[Wu et~al.(2024)Wu, Jiang, Wang, Liu, Liu, Qiao, Ouyang, He, and Zhao]{wu2024ptv3}
Xiaoyang Wu, Li Jiang, Peng-Shuai Wang, Zhijian Liu, Xihui Liu, Yu Qiao, Wanli Ouyang, Tong He, and Hengshuang Zhao.
\newblock {Point Transformer V3}: Simpler faster stronger.
\newblock In \emph{Proceedings of the IEEE/CVF Conference on Computer Vision and Pattern Recognition}, pages 4840--4851, 2024.

\bibitem[Wu and He(2018)]{wu2018gn}
Yuxin Wu and Kaiming He.
\newblock Group normalization.
\newblock In \emph{Proceedings of the European Conference on Computer Vision (ECCV)}, pages 3--19, 2018.

\bibitem[Wu et~al.(2026)Wu, Jia, Yan, Zhang, Zang, Chen, and Han]{wu2026pointevent}
Zongze Wu, Baofeng Jia, Weiqi Yan, Jingyuan Zhang, Yu Zang, Xiaoyu Chen, and Jing Han.
\newblock {PointEvent}: Rethinking event-based tiny object detection via serialized motion evidence accumulation.
\newblock \emph{arXiv preprint arXiv:2609.20066}, 2026.

\bibitem[Xie et~al.(2021)Xie, Wang, Yu, Anandkumar, Alvarez, and Luo]{xie2021segformer}
Enze Xie, Wenhai Wang, Zhiding Yu, Anima Anandkumar, Jose~M. Alvarez, and Ping Luo.
\newblock {SegFormer}: Simple and efficient design for semantic segmentation with transformers.
\newblock In \emph{Advances in Neural Information Processing Systems}, pages 12077--12090, 2021.

\bibitem[Yan et~al.(2026)Yan, Chen, Hou, Cai, Wang, Shi, Zang, and Wang]{yan2026m2euav}
Weiqi Yan, Lixin Chen, Xiangrui Hou, Zhipeng Cai, Youbiao Wang, Yangyang Shi, Yu Zang, and Cheng Wang.
\newblock {M$^2$E-UAV}: A benchmark and analysis for onboard motion-on-motion event-based tiny {UAV} detection.
\newblock \emph{arXiv preprint arXiv:2605.10496}, 2026.

\bibitem[Yuan et~al.(2026)Yuan, Meng, Xi, Zhao, Zhao, Dai, and Wei]{yuan2026seeing}
Maoxun Yuan, Duanni Meng, Ziteng Xi, Tianyi Zhao, Shiji Zhao, Yimian Dai, and Xingxing Wei.
\newblock Seeing through the noise: Improving infrared small target detection and segmentation from noise suppression perspective.
\newblock In \emph{Proceedings of the IEEE/CVF Conference on Computer Vision and Pattern Recognition}, pages 27783--27792, 2026.

\bibitem[Yuan et~al.(2020)Yuan, Chen, and Wang]{yuan2020ocr}
Yuhui Yuan, Xilin Chen, and Jingdong Wang.
\newblock Object-contextual representations for semantic segmentation.
\newblock In \emph{Proceedings of the European Conference on Computer Vision}, pages 173--190, 2020.

\bibitem[Zhang et~al.(2025)Zhang, Li, Gao, Guo, Gao, and Zhang]{zhang2025saist}
Mingjin Zhang, Xiaolong Li, Fei Gao, Jie Guo, Xinbo Gao, and Jing Zhang.
\newblock {SAIST}: Segment any infrared small target model guided by contrastive language-image pretraining.
\newblock In \emph{Proceedings of the IEEE/CVF Conference on Computer Vision and Pattern Recognition}, pages 9549--9558, 2025.

\bibitem[Zhang et~al.(2021)Zhang, Pang, Chen, and Loy]{zhang2021knet}
Wenwei Zhang, Jiangmiao Pang, Kai Chen, and Chen~Change Loy.
\newblock {K-Net}: Towards unified image segmentation.
\newblock In \emph{Advances in Neural Information Processing Systems}, pages 10326--10338, 2021.

\bibitem[Zhu et~al.(2021{\natexlab{a}})Zhu, Su, Lu, Li, Wang, and Dai]{zhu2021deformable}
Xizhou Zhu, Weijie Su, Lewei Lu, Bin Li, Xiaogang Wang, and Jifeng Dai.
\newblock Deformable {DETR}: Deformable transformers for end-to-end object detection.
\newblock In \emph{International Conference on Learning Representations}, 2021{\natexlab{a}}.

\bibitem[Zhu et~al.(2021{\natexlab{b}})Zhu, Zhou, Wang, Hong, Ma, Li, Li, and Lin]{zhu2021cylinder3d}
Xinge Zhu, Hui Zhou, Tai Wang, Fangzhou Hong, Yuexin Ma, Wei Li, Hongsheng Li, and Dahua Lin.
\newblock Cylindrical and asymmetrical {3D} convolution networks for {LiDAR} segmentation.
\newblock In \emph{Proceedings of the IEEE/CVF Conference on Computer Vision and Pattern Recognition}, pages 9939--9948, 2021{\natexlab{b}}.

\end{thebibliography}


\begin{thebibliography}{6}
\providecommand{\natexlab}[1]{#1}
\providecommand{\url}[1]{\texttt{#1}}
\expandafter\ifx\csname urlstyle\endcsname\relax
  \providecommand{\doi}[1]{doi: #1}\else
  \providecommand{\doi}{doi: \begingroup \urlstyle{rm}\Url}\fi

\bibitem[An et~al.(2024)An, Sun, Liu, Liu, Wu, Wang, Van~Gool, and Belongie]{an2024coseg}
Zhaochong An, Guolei Sun, Yun Liu, Fayao Liu, Zongwei Wu, Dan Wang, Luc Van~Gool, and Serge Belongie.
\newblock Rethinking few-shot {3D} point cloud semantic segmentation.
\newblock In \emph{Proceedings of the IEEE/CVF Conference on Computer Vision and Pattern Recognition}, pages 3996--4006, 2024.

\bibitem[Chen et~al.(2025)Chen, Xiao, Dai, He, Li, and An]{chen2025evuav}
Nuo Chen, Chao Xiao, Yimian Dai, Shiman He, Miao Li, and Wei An.
\newblock Event-based tiny object detection: A benchmark dataset and baseline.
\newblock In \emph{Proceedings of the IEEE/CVF International Conference on Computer Vision}, pages 7209--7218, 2025.

\bibitem[Guo et~al.(2026)Guo, Cai, and Quan]{guo2026pact}
Wen Guo, Fulong Cai, and Wuzhou Quan.
\newblock Following the flow: Advection-consistent modeling for event-based small object detection.
\newblock In \emph{Computer Vision -- ECCV 2026}, pages 437--454. Springer, 2026.

\bibitem[Hu et~al.(2020)Hu, Yang, Xie, Rosa, Guo, Wang, Trigoni, and Markham]{hu2020randlanet}
Qingyong Hu, Bo Yang, Linhai Xie, Stefano Rosa, Yulan Guo, Zhihua Wang, Niki Trigoni, and Andrew Markham.
\newblock {RandLA-Net}: Efficient semantic segmentation of large-scale point clouds.
\newblock In \emph{Proceedings of the IEEE/CVF Conference on Computer Vision and Pattern Recognition}, pages 11108--11117, 2020.

\bibitem[Magrini et~al.(2025)Magrini, Marini, Becattini, Berlincioni, Biondi, Pala, and Del~Bimbo]{magrini2025fred}
Gabriele Magrini, Niccol{\`o} Marini, Federico Becattini, Lorenzo Berlincioni, Niccol{\`o} Biondi, Pietro Pala, and Alberto Del~Bimbo.
\newblock {FRED}: The {Florence} {RGB-Event} drone dataset.
\newblock In \emph{Proceedings of the 33rd ACM International Conference on Multimedia}, pages 13170--13176, 2025.

\bibitem[Wu and He(2018)]{wu2018gn}
Yuxin Wu and Kaiming He.
\newblock Group normalization.
\newblock In \emph{Proceedings of the European Conference on Computer Vision (ECCV)}, pages 3--19, 2018.

\end{thebibliography}
}

\end{document}

\maketitlesupplementary

\section{Datasets and Evaluation Protocol}\label{sec:data}

\paragraph{FRED construction and splits.} We derive event-level labels from FRED's frame-level target bounding boxes~\cite{magrini2025fred}. Raw events \((x,y,t,p)\) have a spatial resolution of \(1280\times720\) and timestamps in microseconds. For each frame ending at \(T_k\), its bounding boxes label events between \(T_{k-1}\) and \(T_k\)~\cite{chen2025evuav}. Events inside a box receive the target label and its instance ID, while the remaining events are labeled as background. Boxes are clipped to the sensor boundaries and held fixed within each interval, with smaller boxes taking priority in overlapping regions. After labeling, we scale spatial coordinates isotropically by \(s=346/1280\) and round down to integer coordinates, retaining all events without padding or translation.

Each sequence is divided into non-overlapping 8-second windows, including short final windows and background-only windows. Within each window, timestamps are expressed in relative milliseconds and quantized to 1 ms for sparse coordinates. Spatial coordinates and relative time are normalized by 346, 260, and 8000, respectively. We preserve the original 47 test sequences and use random seed 2025 to divide the original 184 training sequences into 148 training and 36 validation sequences. All windows from a source sequence remain in the same split. Sequence IDs are listed in Section~\ref{sec:fredids}.

\tbl{FRED conversion statistics. Seq. denotes sequences, B denotes billions, and BG clips are background-only clips.\label{t:fredcounts}}{@{\extracolsep{\fill}}lrrrr@{}}{
Split & Seq. & Clips & Events (B) & BG clips\\\midrule
Training & 148 & 2,160 & 15.948473481 & 161\\
Validation & 36 & 520 & 3.646000757 & 29\\
Test & 47 & 660 & 4.473979212 & 67\\
Total & 231 & 3,340 & 24.068453450 & 257\\
}

\paragraph{Evaluation metrics.} We evaluate event-level segmentation using IoU and target-event recall (ACC)~\cite{chen2025evuav}. ACC is defined as \(\mathrm{TP}/(\mathrm{TP}+\mathrm{FN})\). Detection probability $P_d$ and the false-alarm metric $F_a$ are computed over 50 ms windows. IoU, ACC, and $P_d$ are reported as percentages, and tabulated $F_a$ values are in units of $10^{-4}$. For our evaluations, we use a prediction threshold of 0.9. Best results are shown in bold.

\section{Quantitative and Qualitative Results}\label{sec:qualitative}

\tbl{Event segmentation and detection performance on FRED. \label{t:fredcomparison}}{@{\extracolsep{\fill}}lrrrr@{}}{
Method & IoU $\uparrow$ & ACC $\uparrow$ & $P_d$ $\uparrow$ & $F_a$ $\downarrow$\\\midrule
RandLA-Net~\cite{hu2020randlanet} & 77.77 & 86.77 & 76.92 & 0.34\\
PACT~\cite{guo2026pact} & 80.56 & 93.16 & 85.76 & 0.05\\
EV-SpSegNet~\cite{chen2025evuav} & 81.70 & 89.17 & 79.61 & \textbf{0.02}\\
COSeg~\cite{an2024coseg} & 83.04 & 91.37 & 84.24 & 0.72\\
EviLift & \textbf{88.37} & \textbf{96.69} & \textbf{91.48} & 0.12\\
}

\paragraph{Quantitative results on FRED.} 
In Table~\ref{t:fredcomparison}, EviLift achieves the highest IoU,
ACC, and detection probability. It improves IoU by 5.33 percentage
points over COSeg, the strongest prior method on FRED by IoU.
Compared with PACT, which has the highest IoU among the prior
methods compared on EV-UAV, EviLift improves IoU, ACC, and
detection probability on FRED by 7.81, 3.53, and 5.72 points,
respectively. Together with the EV-UAV results, these findings
show that EviLift improves segmentation on both benchmarks.

\begin{figure*}[tp]
\centering
\includegraphics[width=.90\textwidth]{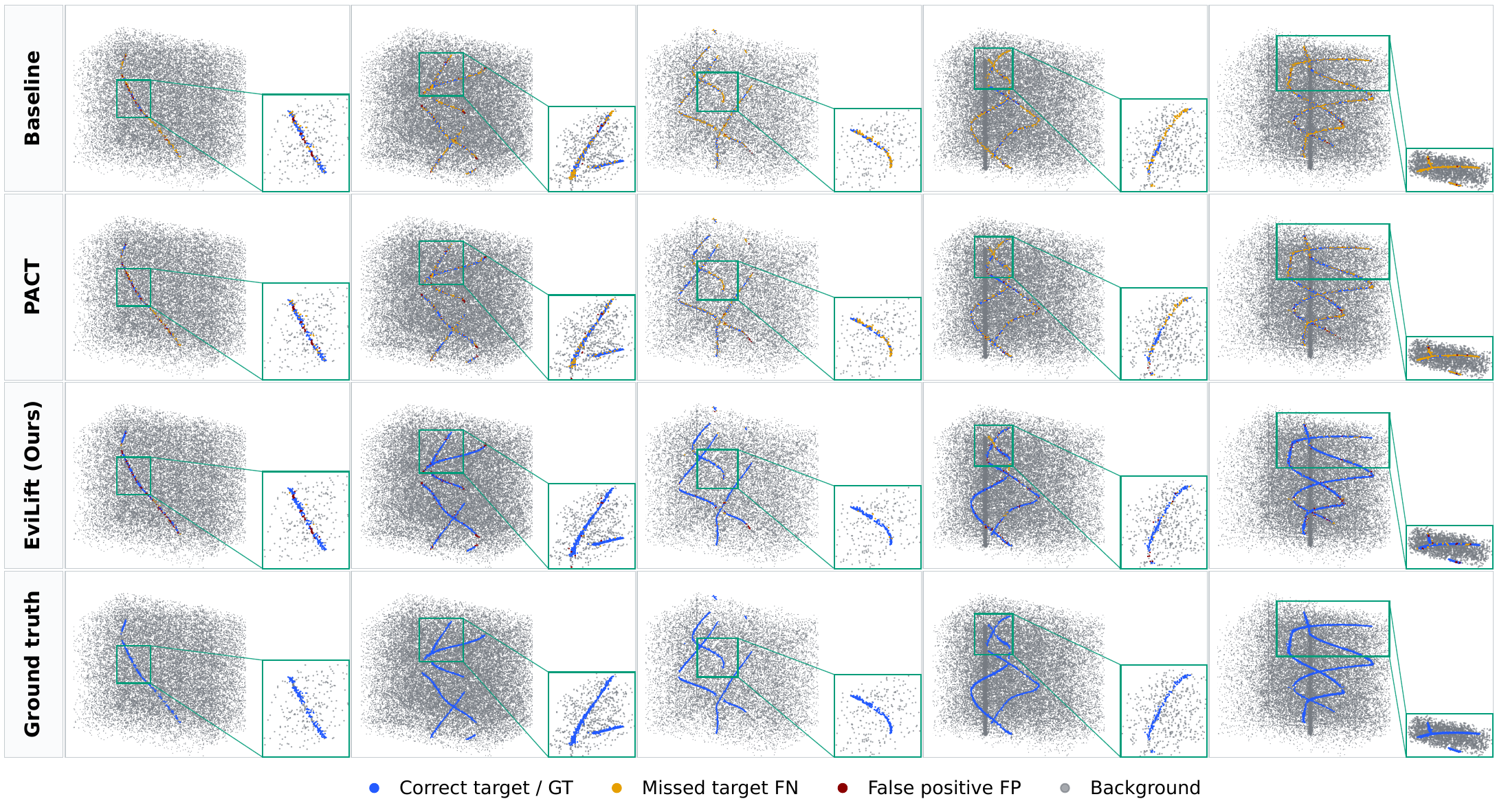}
\caption{Prediction comparisons in EV-UAV~\cite{chen2025evuav} event space. Green boxes mark enlarged local regions. Baseline denotes EV-SpSegNet.\label{f:evuav}}
\vspace{8pt}
\includegraphics[width=.90\textwidth]{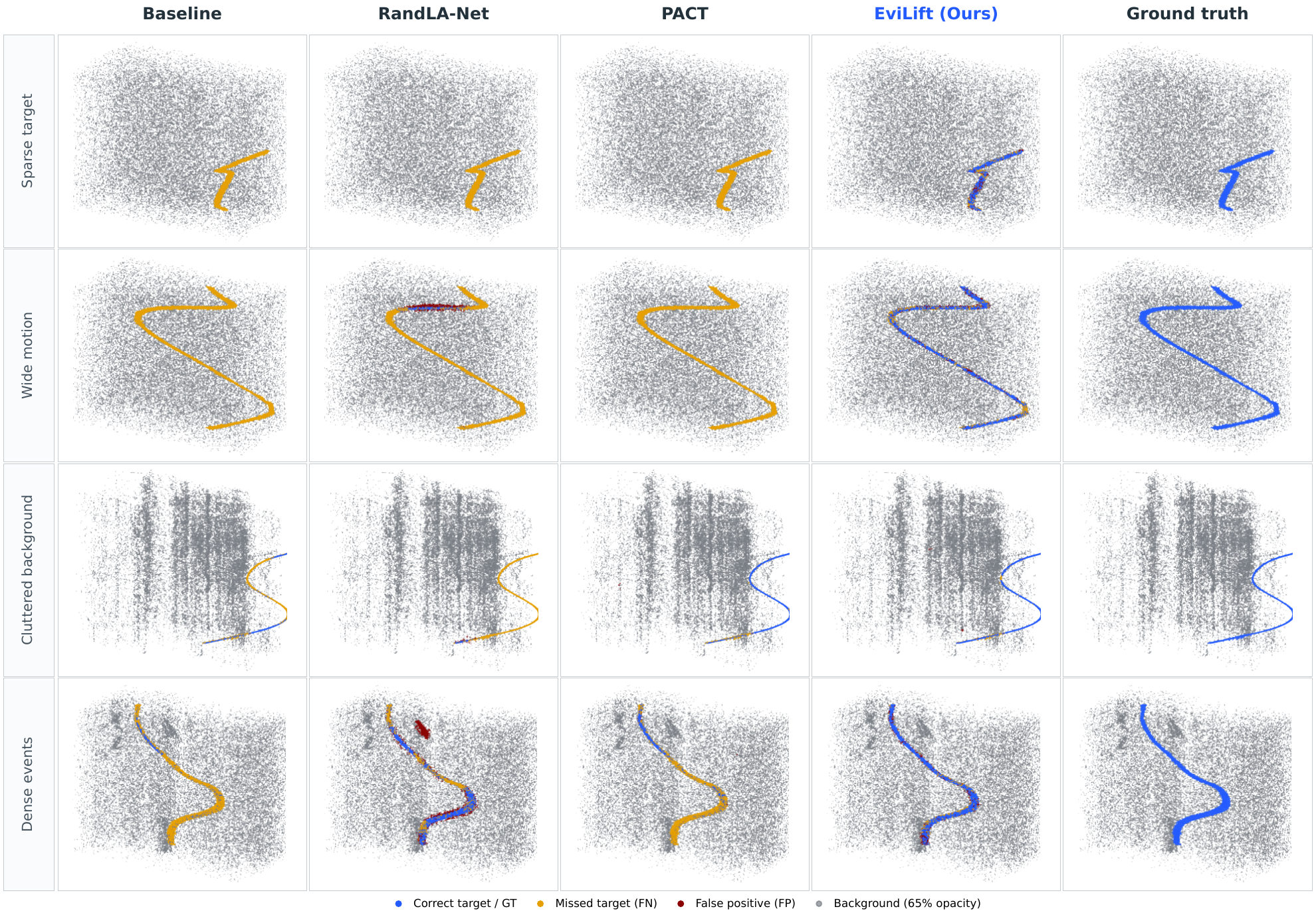}
\caption{Prediction comparisons in FRED event space. Rows show sparse targets, wide motion, cluttered background, and dense events. Columns correspond to Baseline, RandLA-Net, PACT, EviLift, and ground truth. Baseline denotes EV-SpSegNet.\label{f:fred}}
\end{figure*}

\paragraph{Qualitative results on EV-UAV.} In Figure~\ref{f:evuav}, Baseline and PACT miss parts of the target trajectories, leaving gaps that EviLift recovers more completely. The enlarged regions highlight these local differences, showing that EviLift detects more of the sparsely supported target events along the trajectories.

\paragraph{Qualitative results on FRED.} In Figure~\ref{f:fred}, EviLift shows a particularly clear advantage in the sparse-target and wide-motion examples, where the comparison methods miss long trajectory segments while EviLift preserves more complete target structures. In cluttered background, EviLift recovers more target segments. In the dense-event example, its trajectories have fewer interruptions and lack the prominent off-target response visible in RandLA-Net. These examples illustrate its ability to recover targets while distinguishing them from background under different observation conditions.

\section{Segmentation under Challenging Event Conditions}\label{sec:coherence}
\begin{figure}[tbp]\centering\includegraphics[width=.97\linewidth]{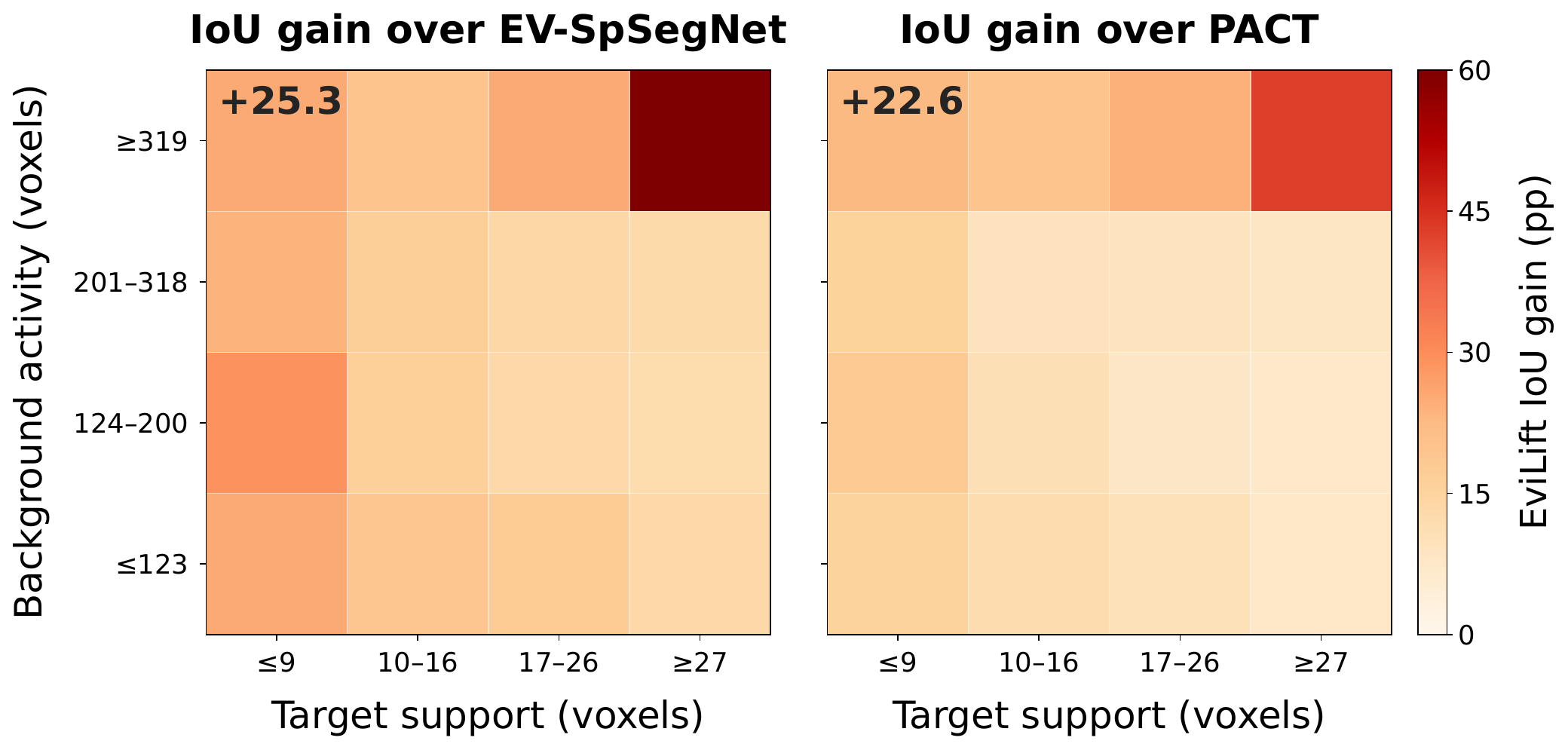}\caption{Mean IoU gains of EviLift over EV-SpSegNet and PACT on EV-UAV,
grouped by target support and background activity. The annotations
highlight gains in windows with sparse targets and high background
activity.\label{f:joint}}\end{figure}

\paragraph{Joint analysis of target support and background activity.} Both target observation support and background activity affect event-level
segmentation. When targets generate few events amid strong background
responses, local motion coherence alone can be misleading.
Figure~\ref{f:joint} groups test windows jointly by target and background
voxel counts to evaluate EviLift across these conditions. EviLift achieves
higher mean IoU than EV-SpSegNet and PACT in all 16 groups. In the group
with the lowest target support and highest background activity, EviLift
improves mean IoU by 25.3 and 22.6 percentage points over EV-SpSegNet and
PACT, respectively. These gains highlight the value of combining local observation
support and scene-level statistics to interpret event responses,
while preserving fine-scale target evidence across scales.

\begin{figure}[tbp]\centering\includegraphics[width=.97\linewidth]{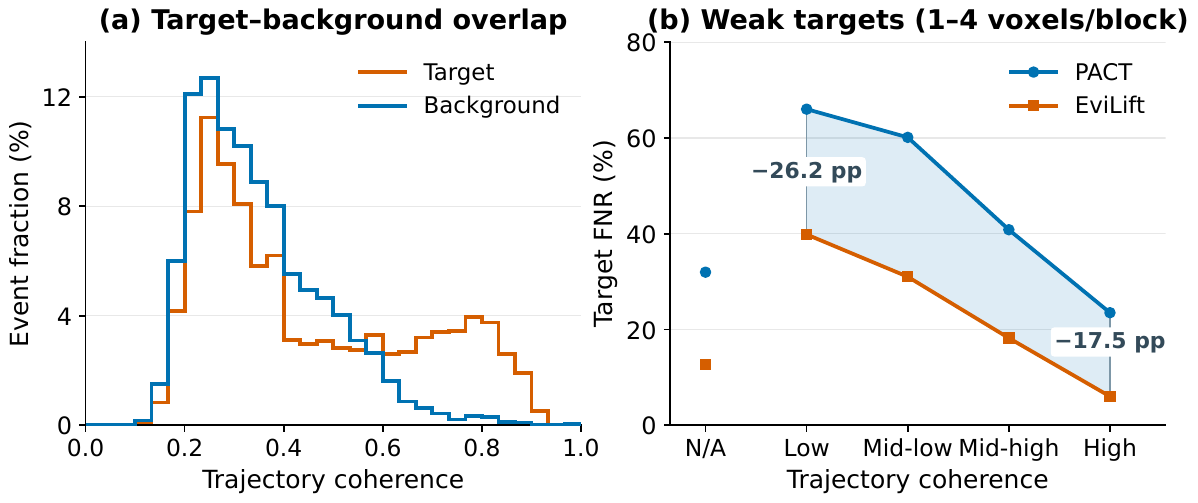}\caption{Local trajectory coherence and sparse-target
misses. (a) Overlapping target and background coherence distributions
under matched conditions. (b) Target-event miss rates in blocks with
1--4 target voxels, grouped by coherence using validation-set
boundaries. N/A denotes insufficient observations.
\label{f:coherence}}\end{figure}

\paragraph{Local trajectory coherence and sparse-target segmentation.}
We measure local coherence by fitting linear trajectories to
all active voxels within spatiotemporal blocks, and compare
the coherence distributions of neighborhoods containing target
and background events under matched observation conditions.
As shown in Figure~\ref{f:coherence}(a), the distributions
overlap substantially, indicating that local motion coherence
alone is insufficient to reliably identify target events:
background activity can also form coherent structures, while
sparse targets may be obscured by patterns dominated by
surrounding activity.
In blocks containing only 1--4 target voxels, EviLift misses
fewer target events than PACT across all coherence groups,
reducing the miss rate from 66.0\% to 39.8\% in the
low-coherence group (Figure~\ref{f:coherence}(b)).
These results show that EviLift more effectively identifies
sparse target events even when local motion lacks coherence.

\section{Robustness Evaluation}\label{sec:robustness}

\begin{figure}[tbp]\centering\includegraphics[width=.97\linewidth]{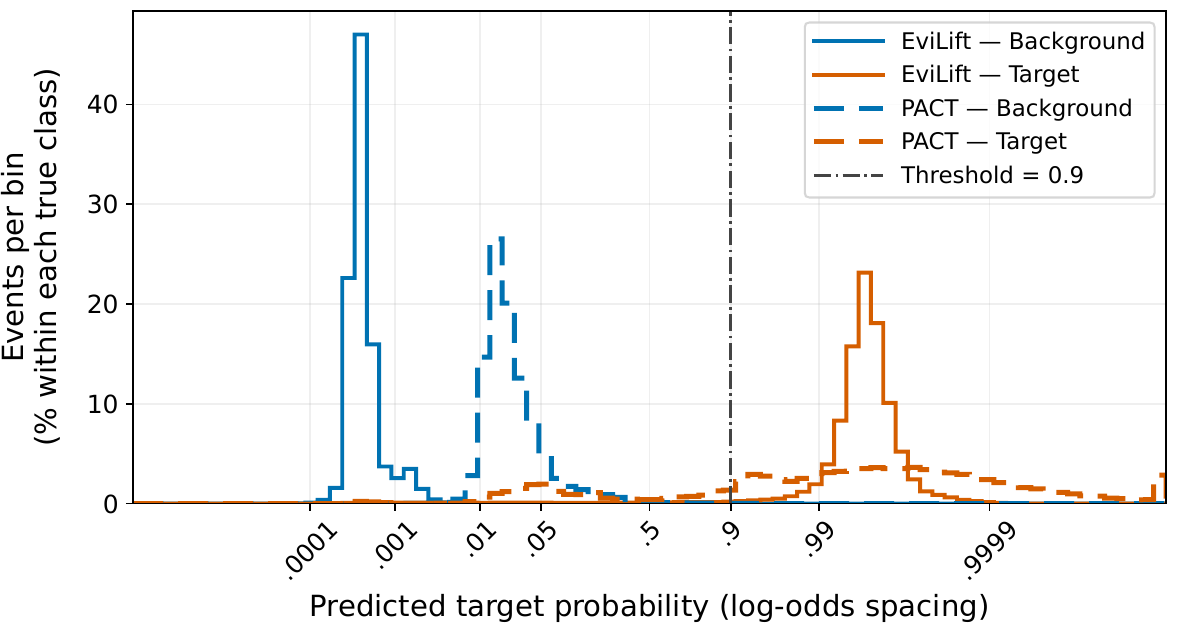}\caption{Prediction score distributions
on EV-UAV. Distributions are normalized separately within each
true class and plotted against predicted target probability
on a log-odds axis. The vertical line marks the prediction
threshold of 0.9.\label{f:threshold}}\end{figure}

\paragraph{Prediction score distributions.} Figure~\ref{f:threshold} shows clearer separation between target
and background scores for EviLift.
Specifically, 99.72\% of background events receive target scores
below 0.05, while 95.69\% of target events receive scores at or
above 0.9. By comparison, PACT assigns intermediate scores to more background
events and low scores to a larger fraction of target events. This clearer separation between target and background scores
suggests that EviLift's predictions are less sensitive to
threshold selection.

\tbl{Event thinning on EV-UAV. EviLift versus PACT. Raw events are randomly retained at inference. Results report means and sample standard deviations over five thinning trials. The 100\% row uses complete inputs.\label{t:thinning}}{@{\extracolsep{\fill}}lrrrr@{}}{
Retention & \multicolumn{2}{c}{EviLift} & \multicolumn{2}{c}{PACT}\\
\cmidrule(lr){2-3}\cmidrule(l){4-5}
(\%) & IoU (\%) & $P_d$ (\%) & IoU (\%) & $P_d$ (\%)\\\midrule
100 & \textbf{91.49} & \textbf{94.71} & 75.90 & 91.84\\
75 & \textbf{91.43 \(\pm\) 0.19} & \textbf{93.50 \(\pm\) 0.26} & 75.68 \(\pm\) 0.20 & 85.16 \(\pm\) 0.55\\
50 & \textbf{89.89 \(\pm\) 0.33} & \textbf{89.44 \(\pm\) 0.43} & 71.26 \(\pm\) 0.37 & 77.32 \(\pm\) 0.39\\
25 & \textbf{82.92 \(\pm\) 1.07} & \textbf{80.14 \(\pm\) 0.82} & 56.75 \(\pm\) 0.65 & 56.13 \(\pm\) 0.70\\
}

\paragraph{Event Thinning.} Table~\ref{t:thinning} shows that EviLift achieves higher IoU and detection probability than PACT at every retention rate. At 25\% retention, its IoU drops by 8.57 points from complete inputs, compared with 19.15 points for PACT, while detection probability drops by 14.57 versus 35.71 points. The IoU advantage grows from 15.59 to 26.17 points, showing that EviLift retains more segmentation accuracy as observations become sparse.

\section{Scene-Shared Normalization}\label{sec:ssn}

\paragraph{Channel-mean retention ablation.} With shared scaling fixed, SSN interpolates between channel centering and sample centering through $\lambda_{\rm ch}$. In Table~\ref{t:ssn},  \(\lambda_{\rm ch}=1\), which fully retains channel offsets,  improves IoU by 2.46 percentage points over \(\lambda_{\rm ch}=0\)  and reduces false alarms by approximately 10.3\%. These gains support preserving deviations of channel means from the scene mean, retaining differences in response levels across channels. Half retention yields an IoU of 87.48\%, below both endpoints, showing that partial retention does not provide an intermediate performance trade-off.

\tbl{Channel-mean retention with shared variance. SSN uses $\lambda_{\rm ch}=1$.\label{t:ssn}}{@{\extracolsep{\fill}}lrrrr@{}}{
Setting & IoU & ACC & $P_d$ & $F_a$\\\midrule
0 & 89.03 & 95.34 & 94.38 & 0.07\\
0.5 & 87.48 & 95.04 & 93.99 & 0.09\\
SSN & \textbf{91.49} & \textbf{95.69} & \textbf{94.71} & \textbf{0.06}\\
}

\begin{figure}[tbp]\centering\includegraphics[width=.97\linewidth]{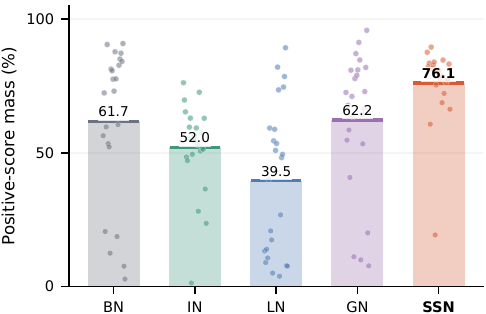}\caption{Fraction of positive gradient--activation
attribution assigned to ground-truth target voxels.
Bars show means over 24 test sequences; dots represent
individual sequences.\label{f:ssn}}\end{figure}

\paragraph{Target attribution.}
We compute positive gradient--activation attribution scores
on decoder features using each model's original classifier,
with the mean target-class logit over all output voxels as
the gradient objective. For each test sequence, we compute
the fraction of total positive attribution assigned to
ground-truth target voxels, then average this fraction over
the 24 test sequences.
As shown in Figure~\ref{f:ssn}, SSN achieves a target
attribution fraction of 76.1\%, exceeding GN~\cite{wu2018gn},
the next-highest method at 62.2\%, by 13.9 percentage points.
This indicates that positive attribution supporting the
target-class output is more concentrated at true target
locations, with a smaller share assigned to background.
This pattern is consistent with SSN's preservation of
channel responses relative to the scene mean, supporting
the use of a scene-shared reference to distinguish target
responses from background activity.

\paragraph{SSN numerical stability constant.} When feature variance is small, \(\epsilon_N\) controls normalization-induced amplification, with smaller values allowing stronger amplification and larger values limiting it, thereby affecting the relative responses of weak targets and background. The default $10^{-3}$ gives the highest IoU. At $10^{-5}$, IoU and detection probability drop by 0.58 and 1.31 percentage points, respectively. At $10^{-2}$, IoU and detection probability decrease while false alarms increase. These results favor $\epsilon_N=10^{-3}$ for balancing segmentation accuracy and detection performance.

\tbl{SSN numerical stability constant. We use $\epsilon_N=10^{-3}$.\label{t:ssneps}}{@{\extracolsep{\fill}}lrrrr@{}}{
Setting & IoU & ACC & $P_d$ & $F_a$\\\midrule
$\epsilon_N=10^{-5}$ & 90.91 & 94.60 & 93.40 & 0.06\\
$\epsilon_N=10^{-4}$ & 89.80 & 93.58 & 92.90 & 0.06\\
$\epsilon_N=10^{-2}$ & 89.75 & 94.08 & 94.28 & 0.07\\
$\epsilon_N=10^{-3}$ & \textbf{91.49} & \textbf{95.69} & \textbf{94.71} & \textbf{0.06}\\
}

\section{Local Count Encoding}\label{sec:lce}

\paragraph{LCE neighborhood sensitivity.} Table~\ref{t:lce} shows that $(r_{xy},r_t)=(8,64)$ achieves the highest IoU. With $r_t=64$ fixed, reducing the spatial semi-axis to 4 or increasing it to 16 lowers IoU by 0.64 and 1.35 percentage points, respectively. This favors a spatial range that captures nearby support without including excessive distant activity. With $r_{xy}=8$ fixed, temporal semi-axes of 16, 32, and 128 all yield lower IoU than 64. Shorter temporal ranges restrict the observations available for counting. At $r_t=32$, false alarms decrease by 31.3\%, but IoU and detection probability also decrease by 0.67 and 2.11 points. Extending the temporal range to 128 lowers IoU by 1.79 points, consistent with more distant activity providing less useful local support. Together, these results favor $(8,64)$ for balancing observation support and locality.

\tbl{LCE neighborhood sensitivity. The spatial and temporal semi-axes are $r_{xy}=r$ and $r_t=r\,s_t$, in voxel units. We vary one semi-axis while fixing the other. We use $(r_{xy},r_t)=(8,64)$.\label{t:lce}}{@{\extracolsep{\fill}}lrrrr@{}}{
$(r_{xy},r_t)$ & IoU & ACC & $P_d$ & $F_a$\\\midrule
$(4,64)$ & 90.85 & 95.30 & \textbf{94.74} & 0.07\\
$(16,64)$ & 90.14 & 94.41 & 93.75 & 0.07\\
$(8,16)$ & 88.44 & 93.95 & 92.14 & 0.06\\
$(8,32)$ & 90.82 & 93.48 & 92.60 & \textbf{0.04}\\
$(8,128)$ & 89.70 & 93.01 & 92.20 & 0.06\\
$(8,64)$ & \textbf{91.49} & \textbf{95.69} & 94.71 & 0.06\\
}

\paragraph{LCE count cap.} A cap of \(n_{\max}=256\) achieves the highest IoU. Lower caps of 64 and 128 reduce IoU to 90.01\% and 90.09\%, respectively, as stronger clipping merges distinct neighborhood counts and limits the activity differences available to the network. Increasing the cap to 512 or removing it also lowers IoU, indicating that preserving a wider count range does not improve segmentation. Although uncapped encoding yields a comparable false-alarm rate, it also lowers detection probability by 1.90 percentage points. These results favor \(n_{\max}=256\) for preserving useful count differences while limiting extreme activity values.

\tbl{LCE count cap. We use $n_{\max}=256$.\label{t:lcecap}}{@{\extracolsep{\fill}}lrrrr@{}}{
Setting & IoU & ACC & $P_d$ & $F_a$\\\midrule
$n_{\max}=64$ & 90.01 & 94.75 & 93.19 & 0.06\\
$n_{\max}=128$ & 90.09 & 94.42 & 93.46 & 0.07\\
$n_{\max}=512$ & 89.63 & 94.27 & 92.62 & 0.07\\
Uncapped & 90.13 & 93.93 & 92.81 & 0.06\\
$n_{\max}=256$ & \textbf{91.49} & \textbf{95.69} & \textbf{94.71} & \textbf{0.06}\\
}

\section{Paired Connectivity Completion}\label{sec:pct}
\begin{figure}[tbp]\centering\includegraphics[width=.97\linewidth]{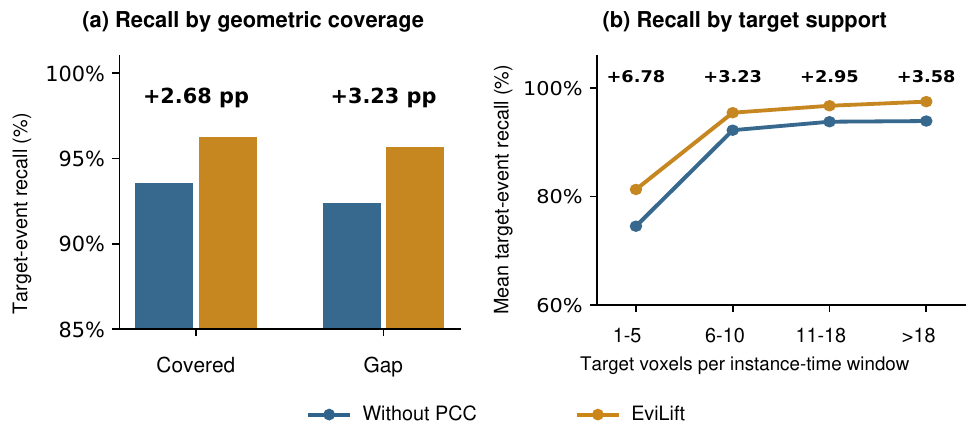}\caption{Target recovery by geometric coverage and target support. (a) ACC at locations with and without direct downsampling connections before PCC. (b) Instance--time windows are grouped by the number of distinct target voxels, with event recall averaged across windows within each group.\label{f:support}}\end{figure}

\paragraph{Target recovery at connection gaps.} Figure~\ref{f:support}(a) shows ACC improvements at both covered and gap locations, with a larger gain in the gap group (3.23 vs. 2.68 percentage points). Figure~\ref{f:support}(b) shows the largest gain for instance--time windows containing only 1--5 target voxels (6.78 points). Together, these results support PCC's role in improving target recovery through additional cross-scale connections, particularly when target observations are sparse.

\tbl{ACC (\%) on target events affected by missing downsampling
connections at the inputs to encoder stages 3 and 4, covering
17,976 and 13,290 events, respectively. Groups are defined using
the network without PCC and a temporal kernel width of 3.
The Stage 4 group excludes events already unreachable at Stage 3. Wider temporal convolution increases the temporal kernel size
of the downsampling convolutions from 3 to 4 with PCC disabled. ACC is computed from the final predictions.\label{t:pccgap}}
{@{\extracolsep{\fill}}lrr@{}}{
Setting & Stage 3 & Stage 4\\\midrule
Without completion & 92.42 & 93.07\\
Wider temporal convolution & 94.50 & 95.09\\
PCC & \textbf{95.65} & \textbf{96.35}\\
}

\paragraph{ACC at connection gaps.}
Table~\ref{t:pccgap} shows that PCC improves ACC over disabling
completion by 3.23 and 3.28 percentage points for the Stage 3
and Stage 4 groups, respectively. Wider temporal convolution
also improves ACC, but PCC achieves further gains of 1.15
and 1.26 points. These results show that retaining the original
convolution and adding connections for uncovered locations
provides better target recovery than simply increasing the
temporal kernel size.

\begin{figure}[tbp]\centering\includegraphics[width=\linewidth]{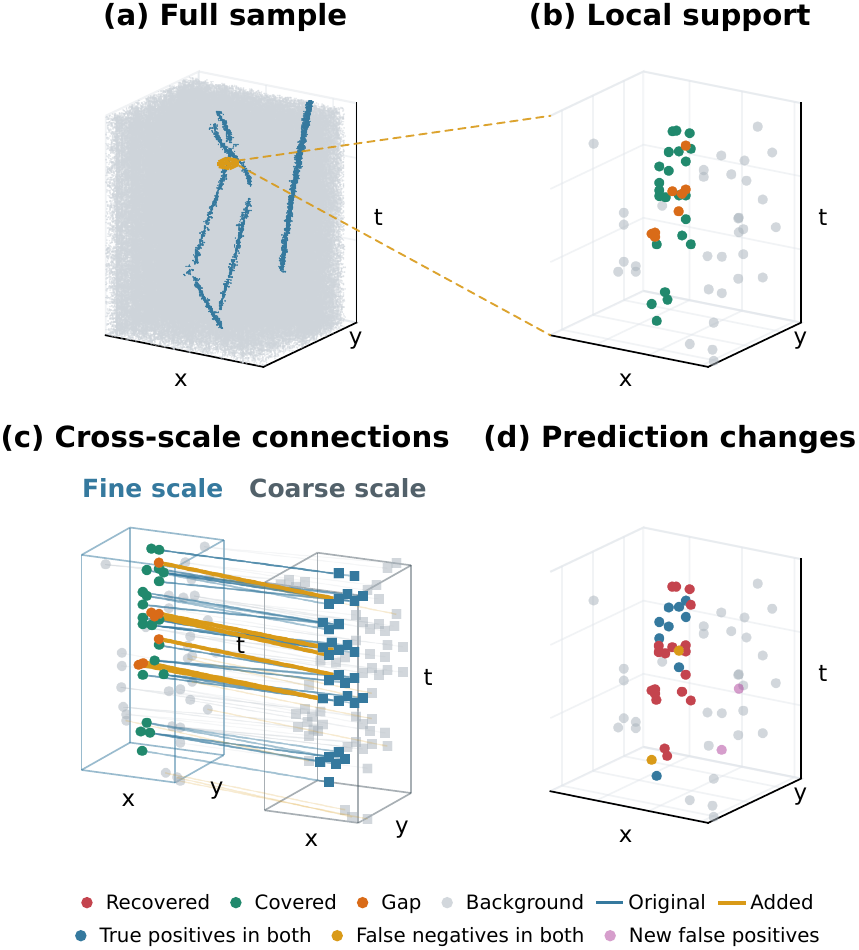}\caption{Connection gaps and target recovery in a validation example. (a--b) Full scene and enlarged view highlighting covered and gap locations. (c) Original and PCC-added cross-scale connections. (d) Prediction changes after adding PCC.\label{f:local}}\end{figure}

\paragraph{Local Connection Example.} Figure~\ref{f:local} shows locations near a target that lack direct downsampling connections. PCC adds paths through which fine-scale responses at these locations enter coarse representations and return with decoder context. The recovered targets illustrate the benefit of providing these propagation routes in this example.

\tbl{Event thinning on EV-UAV. Effect of PCC. The protocol follows Table~\ref{t:thinning}, with identical retained events used for EviLift and Without PCC.\label{t:thinningpcc}}{@{\extracolsep{\fill}}lrrrr@{}}{
Retention & \multicolumn{2}{c}{EviLift} & \multicolumn{2}{c}{Without PCC}\\
\cmidrule(lr){2-3}\cmidrule(l){4-5}
(\%) & IoU (\%) & $P_d$ (\%) & IoU (\%) & $P_d$ (\%)\\\midrule
100 & \textbf{91.49} & \textbf{94.71} & 87.45 & 93.86\\
75 & \textbf{91.43 \(\pm\) 0.19} & \textbf{93.50 \(\pm\) 0.26} & 86.17 \(\pm\) 0.29 & 91.64 \(\pm\) 0.23\\
50 & \textbf{89.89 \(\pm\) 0.33} & \textbf{89.44 \(\pm\) 0.43} & 83.62 \(\pm\) 0.13 & 87.29 \(\pm\) 0.44\\
25 & \textbf{82.92 \(\pm\) 1.07} & \textbf{80.14 \(\pm\) 0.82} & 75.17 \(\pm\) 0.47 & 78.65 \(\pm\) 0.52\\
}

\paragraph{Event Thinning.} Table~\ref{t:thinningpcc} compares EviLift with the model without PCC to assess the contribution of connection completion. Removing PCC increases the IoU drop at 25\% retention from 8.57 to 12.28 points, consistent with additional cross-scale paths helping the model use remaining target evidence. PCC reduces the IoU drop by 3.71 points and the detection-probability drop by 0.64 points, with the larger benefit observed in IoU.

\section{Detail-Preserving Cross-Scale Refinement}\label{sec:dpcr}

\paragraph{Within-group feature-dispersion evaluation.} We compare DPCR with \textbf{skip fusion}, which combines original fine features and coarse features through an MLP, and \textbf{concatenation synthesis}, which shares DPCR's encoder and saved residual information but replaces paired synthesis with MLP fusion.  Dispersion is measured as the mean squared distance from the group mean using the full model's pre-aggregation features and stride (2,2,4). Validation-set tertiles are computed separately for groups of 2, 3--4, 5--8, and 9--16 voxels to control for group size, then used to define identical test subsets for all models. Table~\ref{t:dpcrdisp} shows that DPCR achieves the highest IoU across all groups.  Compared with skip fusion, DPCR improves IoU by 3.11, 2.45, and 2.40 percentage points at low, medium, and high dispersion, respectively, showing the benefit of structured reconstruction over directly fusing preserved fine features with coarse context. Compared with concatenation synthesis, which retains the same residual information but uses MLP fusion, DPCR yields larger gains at medium and high dispersion (6.27 and 5.49 points) than at low dispersion (1.40 points). By adding each residual back to its corresponding prediction, DPCR explicitly preserves location-specific details, and these gains support paired synthesis when fine features within a group differ substantially.

\tbl{IoU (\%) grouped by feature differences before aggregation.
Fine voxels mapped to the same coarse cell form a group.
Low, Mid, and High indicate increasing differences among features
within a group, using validation-set thresholds determined
separately for each group-size range. Single denotes groups
containing only one voxel. The four subsets contain 52,915,
7,931, 3,816, and 6,745 target events, respectively.
\label{t:dpcrdisp}}{@{\extracolsep{\fill}}lrrrr@{}}{
Method & Single & Low & Mid & High\\\midrule
Skip fusion & 89.03 & 93.48 & 94.95 & 93.78\\
Concatenation synthesis & 88.98 & 95.19 & 91.13 & 90.69\\
DPCR & \textbf{90.43} & \textbf{96.59} & \textbf{97.40} & \textbf{96.18}\\
}

\paragraph{DPCR hidden dimension and placement.} We vary the hidden dimension of the predictor and updater to
assess the capacity required for cross-scale reconstruction.
Using $2C$ hidden channels achieves higher IoU, ACC, and detection
probability than either $C$ or $4C$, indicating that increasing
capacity beyond $2C$ provides no additional benefit.
Applying DPCR at Stage 2 preserves fine-scale details before
deeper aggregation for reconstruction during decoding.
Moving DPCR to Stage 3 reduces IoU by 1.32 percentage points,
while applying it at both stages reduces IoU by 3.30 points
and lowers both detection probability and false alarms.
These results favor preserving details at Stage 2, with no
additional benefit from also applying DPCR at Stage 3.

\tbl{DPCR hidden dimension and placement.
Hidden dimension denotes the number of hidden channels in the
predictor and updater. Stage numbers identify the encoder stages
where DPCR stores fine-scale details for reconstruction during
decoding. DPCR uses a hidden dimension of $2C$ at Stage 2. \label{t:dpcrsize}}{@{\extracolsep{\fill}}lrrrr@{}}{
Setting & IoU & ACC & $P_d$ & $F_a$\\\midrule
Hidden dim. $C$ & 89.92 & 94.29 & 92.60 & 0.06\\
Hidden dim. $4C$ & 89.94 & 94.75 & 93.11 & 0.07\\
Stage 3 & 90.17 & 94.64 & 94.13 & 0.06\\
Stages 2 and 3 & 88.19 & 91.68 & 92.00 & \textbf{0.06}\\
DPCR & \textbf{91.49} & \textbf{95.69} & \textbf{94.71} & 0.06\\
}

\section{Reliability-Constrained Supervision}\label{sec:rcs}

\paragraph{Weight allocation.} We compare three weight-allocation schemes within RCS. Class-uniform assigns equal weights to events within each class. Global budget preserves a single weight budget across all events, whereas class budget preserves separate budgets for target and background events. Both budget controls disable shrinkage. RCS adds shrinkage to the class-budget scheme. All configurations include Dice loss. 
In Table~\ref{t:losscontrols}, class-wise budgets improve IoU
by 0.59 percentage points and detection probability by 1.22 points
over a global budget while reducing false alarms. These gains
support preserving separate weight budgets for target and background
events. Adding shrinkage further improves IoU by 0.43 points,
with lower detection probability.
Full RCS also exceeds class-uniform weighting by 0.65 IoU points,
supporting moderate shrinkage that limits weight concentration
while retaining within-class reliability differences.

\tbl{Weight allocation with the complete architecture fixed. $F_a$ is reported in units of $10^{-4}$. \label{t:losscontrols}}{@{\extracolsep{\fill}}lrrrr@{}}{
Setting & IoU \(\uparrow\) & ACC \(\uparrow\) & $P_d$ \(\uparrow\) & $F_a$ \(\downarrow\)\\\midrule
Class-uniform & 90.84 & 95.15 & 94.63 & 0.07\\
Global budget & 90.47 & 94.74 & 93.69 & 0.06\\
Class budget & 91.06 & 95.09 & \textbf{94.91} & 0.06\\
RCS & \textbf{91.49} & \textbf{95.69} & 94.71 & \textbf{0.06}\\
}

\paragraph{RCS reliability neighborhood.} The reliability neighborhood determines which nearby voxels contribute to the supervision weights. Compared with $3\times3\times3$, the default $3\times3\times5$ improves IoU by 0.55 percentage points and detection probability by 1.18 points, with higher ACC and fewer false alarms. This favors extending temporal support while maintaining a compact spatial neighborhood. Expanding the spatial extent to $5\times5$ also lowers IoU and increases false alarms relative to the default. Together, these results support $3\times3\times5$ for balancing temporal evidence with spatial locality.

\tbl{RCS reliability neighborhood. We use $3\times3\times5$, with other settings fixed.\label{t:rcswindow}}{@{\extracolsep{\fill}}lrrrr@{}}{
Setting & IoU & ACC & $P_d$ & $F_a$\\\midrule
$3\times3\times3$ & 90.94 & 95.44 & 93.53 & 0.07\\
$5\times5\times3$ & 90.01 & \textbf{95.71} & 94.11 & 0.08\\
$5\times5\times5$ & 89.63 & 95.37 & 93.88 & 0.07\\
$3\times3\times5$ & \textbf{91.49} & 95.69 & \textbf{94.71} & \textbf{0.06}\\
}
\paragraph{Dice weight.}
Table~\ref{t:sweep} evaluates the contribution and weight of
Dice loss. Removing Dice lowers IoU and detection probability
by 1.04 and 1.71 percentage points, respectively, supporting
the contribution of overlap supervision alongside weighted BCE.
Among the tested weights, $\lambda_D=1$ achieves the highest
IoU, ACC, and detection probability, improving IoU over
$\lambda_D=0.5$ and $\lambda_D=2$ by 1.55 and 0.68 points,
respectively. These results favor $\lambda_D=1$ for combining
overlap supervision with event-wise classification.

\tbl{Dice loss weight sensitivity on the EV-UAV test set,
with $\beta=0.5$ fixed. We use $\lambda_D=1$.
\label{t:sweep}}{@{\extracolsep{\fill}}lrrrr@{}}{
Setting & IoU & ACC & $P_d$ & $F_a$\\\midrule
$\lambda_D=0$ & 90.45 & 94.36 & 93.00 & 0.06\\
$\lambda_D=0.5$ & 89.94 & 94.13 & 94.24 & 0.07\\
$\lambda_D=2$ & 90.81 & 95.23 & 94.59 & 0.06\\
$\lambda_D=1$ & \textbf{91.49} & \textbf{95.69} & \textbf{94.71} & \textbf{0.06}\\
}

\section{FRED Sequence Assignments}\label{sec:fredids}

The following original FRED sequence IDs are recorded in the split manifest. All windows from a sequence belong to the corresponding split. The original test split is retained, and validation sequences are selected from the original training split using random seed 2025.

\paragraph{Training (148 sequences).} 0, 1, 3, 4, 5, 6, 7, 10, 11, 13, 16, 17, 18, 19, 22, 23, 24, 25, 26, 27, 28, 30, 31, 32, 35, 37, 38, 40, 42, 43, 44, 45, 47, 48, 50, 52, 53, 54, 55, 56, 57, 58, 61, 62, 67, 68, 69, 70, 71, 72, 74, 75, 77, 78, 79, 81, 84, 85, 86, 87, 88, 89, 92, 94, 97, 99, 100, 101, 103, 104, 105, 106, 107, 108, 112, 113, 116, 117, 118, 119, 120, 121, 123, 124, 125, 126, 130, 131, 133, 134, 135, 136, 137, 141, 143, 144, 145, 146, 147, 150, 151, 155, 156, 157, 158, 160, 161, 165, 166, 168, 169, 170, 171, 173, 174, 175, 176, 177, 180, 181, 183, 184, 185, 189, 190, 191, 193, 197, 198, 199, 201, 204, 206, 207, 208, 209, 211, 213, 214, 215, 218, 220, 222, 224, 225, 227, 228, 229.

\paragraph{Validation (36 sequences).} 2, 14, 15, 33, 36, 49, 59, 66, 73, 76, 82, 91, 95, 96, 98, 102, 109, 122, 132, 140, 148, 149, 159, 164, 172, 182, 186, 188, 192, 200, 203, 205, 212, 216, 221, 226.

\paragraph{Test (47 sequences).} 8, 9, 12, 20, 21, 29, 34, 39, 41, 46, 51, 60, 63, 64, 65, 80, 83, 90, 93, 110, 111, 114, 115, 127, 128, 129, 138, 139, 142, 152, 153, 154, 162, 163, 167, 178, 179, 187, 194, 195, 196, 202, 210, 217, 219, 223, 230.

{
    \small
    \bibliographystyle{ieeenat_fullname}
    \bibliography{main}
}